\documentclass[letterpaper]{article}
\usepackage[margin=0.8in]{geometry}\usepackage{times}\twocolumn
\usepackage[hyphens]{url}
\usepackage{graphicx}
\usepackage{natbib}
\usepackage{caption}
\usepackage{amsmath,amssymb,amsthm,booktabs,array,tikz}
\usetikzlibrary{arrows.meta,backgrounds,fit,positioning,shapes.geometric}

\newtheorem{theorem}{Theorem}
\newtheorem{proposition}{Proposition}
\newtheorem{corollary}{Corollary}
\title{Controlled Mechanism Migration: Joint Intervention and Polyhedral Dynamic Control}
\author{Yusen Wu \qquad Xiaotie Deng\\Peking University}\date{}

\begin{document}
\setlength{\emergencystretch}{4em}
\maketitle
\begin{abstract}
Replacing a deployed market mechanism takes a sequence of decisions while the
old mechanism remains active. We study a platform that retires old-channel
capacity and pays selected participants to move to a new market. Retirement
lowers every waiting participant's value of staying and the payment needed to
recruit a target; one paid move can then trigger unpaid moves. Since retirement
persists, a migration threshold reached tomorrow may determine today's best
action. We give an exact finite-horizon feedback recursion that carries these
future thresholds backward when response and reward regions have finite affine
boundaries and their boundary optima are attained. In a $k$-agent construction,
joint control costs a factor $k$ less than either single-lever restriction.
Complementary gains give an order-independent migration closure that identifies
paid and organic entrants. A three-agent case shows the future-threshold choice;
exact two- to eight-agent studies examine persistent migration, and a separate
six-agent benchmark isolates backward propagation. Split-market first-price
simulations with up to 5,137 advertisers examine composition and a specified
coordination benefit.
\end{abstract}
\section{Introduction}
Deployed online mechanisms are rarely replaced at once. During an auction-format transition, the incumbent channel remains valuable, bidders must update their bidding and pacing systems, and the destination pool becomes attractive as its composition improves. The designer therefore chooses a \emph{migration path}. A participant joining today compares the new rule against an active legacy option and a switching cost; its decision also changes the environment faced by later participants.

Consider an ad exchange moving from a priority channel that checks demand
sources in order to a first-price auction where the winner pays its own bid,
a transition also seen in deployed exchanges~\cite{google2019firstprice}.
Retiring old-channel capacity lowers what every waiting advertiser can earn
by staying; a credit instead helps one advertiser move. These controls
may substitute locally yet complement one another when one paid move triggers several
unpaid moves. Equal adoption rates can also produce different prices and bidder
composition because adopter identities matter.

The active legacy option makes migration a path-dependent control problem: retirement
changes common incentives, while adoption changes destination composition.
A locally expensive paid first entrant (a seed) can thus be optimal if it improves the destination market
and removes future subsidies. The control object must combine institutional
retirement, targeted transfers, endogenous cascades, and continuation values.

We formalize this problem as \emph{controlled mechanism migration}: a platform
chooses legacy retirement and targeted offers, then observes an irreversible
adoption response. Its feedback policy tracks who has migrated and how much
legacy capacity remains. Figure~\ref{fig:overview} uses the exact three-agent
instance detailed in the appendix to show the timing. An agent's \emph{gain}
is its benefit from joining minus its benefit from waiting, after switching
cost. At date 0, retiring $.45$ of legacy capacity leaves agent 0 with a $.15$
shortfall, which a targeted payment covers. Agent 1 still prefers to wait. At
date 1, the same retirement level makes agent 1 willing to join for free; its
entry then makes agent 2 willing to join for free. Thus a threshold reached
tomorrow determines the retirement chosen today. The appendix gives the
exact calculation.
In the figure, $S_t$ is the set of migrants at date $t$, $b_t$ is retirement
already committed, $A_t$ is the offered set, and $x_t$ is the retirement level
chosen at that date.

\begin{figure*}[t]
  \centering
  \begin{tikzpicture}[
  x=1cm,y=1cm,>=Latex,
  panel/.style={rounded corners=5pt,draw=black!55,fill=black!1,line width=.7pt},
  title/.style={font=\bfseries\small,anchor=north west},
  item/.style={rounded corners=3pt,draw=black!55,fill=white,
    align=center,font=\footnotesize,minimum height=.65cm,inner sep=2pt},
  platform/.style={item,fill=blue!12,draw=blue!65!black},
  legacy/.style={item,fill=orange!13,draw=orange!75!black},
  newpool/.style={item,fill=green!12,draw=green!55!black},
  future/.style={item,fill=violet!10,draw=violet!70!black},
  paid/.style={circle,draw=blue!75!black,fill=blue!14,
    minimum size=.64cm,inner sep=0pt,font=\small\bfseries},
  free/.style={circle,draw=green!60!black,fill=green!13,
    minimum size=.64cm,inner sep=0pt,font=\small\bfseries},
  arrow/.style={->,line width=.8pt,draw=black!65,shorten <=2pt,shorten >=2pt},
  back/.style={->,dashed,line width=.8pt,draw=violet!75!black,
    shorten <=2pt,shorten >=2pt}
]
\node[panel,minimum width=5.2cm,minimum height=3.35cm] (pa) at (0,0) {};
\node[title] at ([xshift=2mm,yshift=-1.5mm]pa.north west)
  {A. One joint decision};
\node[platform,text width=2.15cm] (control) at (0,.83)
  {Platform at date 0};
\node[legacy,text width=1.62cm] (retire) at (-1.20,-.40)
  {retire legacy\\to $x_0=.45$};
\node[platform,text width=1.62cm] (offer) at (1.20,-.40)
  {offer agent 0\\payment $.15$};
\draw[arrow] (control.south west) -- (retire.north);
\draw[arrow] (control.south east) -- (offer.north);
\node[font=\footnotesize,text=black!70] at (0,-1.28)
  {Initial state: $S_0=\varnothing$, $b_0=0$};

\node[panel,minimum width=5.2cm,minimum height=3.35cm] (pb) at (5.55,0) {};
\node[title] at ([xshift=2mm,yshift=-1.5mm]pb.north west)
  {B. Paid-to-organic cascade};
\node[paid] (a0) at (4.42,.27) {0};
\node[free] (a1) at (5.55,.27) {1};
\node[free] (a2) at (6.68,.27) {2};
\draw[arrow] (a0.east) -- (a1.west);
\draw[arrow] (a1.east) -- (a2.west);
\node[font=\footnotesize,text=blue!70!black] at (4.42,-.36) {paid};
\node[font=\footnotesize,text=green!45!black] at (5.55,-.36) {free};
\node[font=\footnotesize,text=green!45!black] at (6.68,-.36) {free};
\node[font=\footnotesize] at (5.55,-.90)
  {Date 0: $S_1=\{0\}$};
\node[font=\footnotesize] at (5.55,-1.26)
  {Date 1: $S_2=\{0,1,2\}$};

\node[panel,minimum width=5.35cm,minimum height=3.35cm] (pc) at (11.18,0) {};
\node[title] at ([xshift=2mm,yshift=-1.5mm]pc.north west)
  {C. Future boundary, current action};
\node[item,text width=1.05cm] (state) at (9.38,.60) {state\\$(S_t,b_t)$};
\node[platform,text width=1.17cm] (choice) at (11.18,.60)
  {choose\\$(A_t,x_t)$};
\node[newpool,text width=1.05cm] (next) at (12.98,.60)
  {closure\\$S_{t+1}$};
\draw[arrow] (state.east) -- (choice.west);
\draw[arrow] (choice.east) -- (next.west);
\node[future,text width=2.7cm] (boundary) at (11.18,-.78)
  {Next-date entry threshold $x=.45$};
\draw[back] (boundary.north) -- (choice.south);
\node[font=\footnotesize,text=black!70] at (11.18,-1.40)
  {Today stops at the future threshold};
\end{tikzpicture}
  \caption{A three-agent migration path. (A) The platform combines partial retirement with a targeted payment. (B) Agent 0 migrates for payment at date 0; agent 1 enters at date 1 and then activates agent 2 without further payments. (C) The date-1 threshold at $x=.45$ determines the date-0 retirement choice.}
  \label{fig:overview}
\end{figure*}
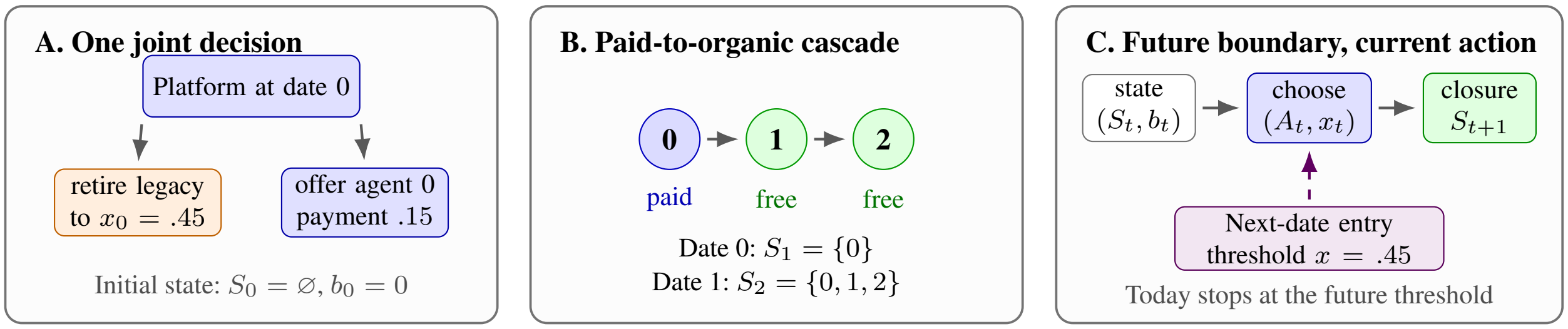

Our contributions are threefold.
\begin{enumerate}
\item We identify the \emph{incidence coupling} between an institutional action
and targeted transfers. Joint cover is NP-hard, and one $k$-agent instance
makes \emph{both} single-lever restrictions cost $k$ times the joint optimum. An
action-consistent least closure separates paid seeds from organic migration.
\item We show how to optimize retirement chosen on a continuum. Today's choice
becomes tomorrow's minimum retirement level, so it can be best to pay one
participant to enter today while setting retirement at another participant's
\emph{future} threshold. Our polyhedral dynamic recursion finds such thresholds by carrying
future-value boundaries backward. It also covers cases where prior retirement
directly changes later gains and rewards.
\item We test future-boundary propagation in 16 six-agent, three-period
instances that recompute adoption each date. Separate exact two- to eight-agent studies retain
migrant identities and show how paid entry can start later unpaid cascades.
Four- and six-agent instances also combine persistence with inherited-state
gain events; the six-agent identity benchmark enumerates all 64 seed subsets. Ten-agent networks and
first-price markets of up to 5,137 advertisers test joint intervention and
composition effects.
\end{enumerate}

\section{Related Work}
Targeted coordination subsidies identify agents with high outward and low inward
externalities~\cite{sakovics2012who}; minimum-target seeding minimizes the
intervention required to attain prescribed reach~\cite{goyal2013minimizing}; and
influence maximization studies static, dynamic, and adaptive selection
~\cite{kempe2003maximizing,zhang2015dynamic,wilder2018field,tang2021adaptive}.
These lines explain whom or when to seed. Controlled mechanism migration adds a
live incumbent option that the platform can retire, changing every waiter's
incentive and the cost of targeted offers.

Network-intervention models target standalone returns~\cite{galeotti2020targeting},
allocate partial incentives~\cite{demaine2014partial}, or jointly change returns
and links~\cite{kor2025joint}. Our institutional lever removes a live outside
option, changes seed deficits, and passes the resulting adoption set to future
decisions. This coupling drives the same-instance separation and dynamic action
boundaries.

Robust influence maximization~\cite{wilder2017uncharted,he2016robust} and robust
control~\cite{behzadian2021percentile} address parameter or transition ambiguity.
Here, heterogeneous intervals bound action-dependent join-minus-wait gains and jointly
certify closure, seed acceptance, and the resulting Bellman decision.

Incumbent-platform migration explains strategic delay and lock-in when users
receive migration opportunities~\cite{biglaiser2022migrating}.  Dynamic adoption
subsidies study how forward-looking adopters time entry under a subsidy
trajectory~\cite{langer2022subsidies}. Our feedback actions
jointly retire the incumbent and target named agents, retain adopter composition
in the state, and feed the induced closure into a finite controller.  The
distinction is summarized in Table~\ref{tab:closest}.

Dynamic and sequential mechanism design centers incentive compatibility,
private information, and changing commitment across allocation dates
\cite{athey2013efficient,bester2001contracting,skreta2006sequentially}. Our object
is the transition \emph{between} deployed mechanisms while a legacy option remains
active. We optimize the feedback path induced by declared continuation-adjusted
response gains.

Symbolic dynamic programming already optimizes continuous actions with
piecewise-linear dynamics and rewards~\cite{zamani2012symbolic}; later work also
handles transitions defined by linear programs~\cite{jeong2021symbolic}. Our
question is which action boundaries matter when a mechanism is being replaced.
Retirement changes every waiting agent's gain and the deficits of named offers;
the resulting paid seeds change the least migration closure. Because retirement
persists, future closure thresholds can determine today's action. We construct
these migration-specific boundaries and propagate them backward to obtain an
exact, attained feedback action.

\begin{table*}[t]
\centering\small
\setlength{\tabcolsep}{3pt}
\caption{Closest technical lines, their control objects, and guarantees.}
\label{tab:closest}
\begin{tabular}{>{\raggedright\arraybackslash}p{0.28\textwidth}
                >{\raggedright\arraybackslash}p{0.20\textwidth}
                >{\raggedright\arraybackslash}p{0.19\textwidth}
                >{\raggedright\arraybackslash}p{0.25\textwidth}}
\toprule
Work & Designer's control & State kept & Main result \\
\midrule
Coordination subsidies~\cite{sakovics2012who} & Targeted payments & Agent identities & Targeting characterization \\
Network intervention~\cite{galeotti2020targeting,demaine2014partial,kor2025joint} & Incentives or links & Network & Welfare and influence guarantees \\
Min-target seeding~\cite{goyal2013minimizing} & Seed set & Reach statistic & Bicriteria cover \\
Dynamic influence~\cite{zhang2015dynamic,wilder2018field,tang2021adaptive} & Seeds over time & Diffusion state & Timing and adaptive bounds \\
Incumbent migration~\cite{biglaiser2022migrating} & Migration opportunities & Adoption state & Equilibrium lock-in \\
Dynamic adoption subsidies~\cite{langer2022subsidies} & Aggregate subsidy path & Adoption level & Optimal subsidy trajectory \\
Symbolic dynamic programming~\cite{zamani2012symbolic,jeong2021symbolic} & Continuous action & Discrete/continuous state & Exact continuous-action backup \\
\textbf{This paper} & \textbf{Incumbent retirement and named offers} & \textbf{Adopter identities and inherited retirement} & \textbf{Joint-control separation and exact dynamic event recursion} \\
\bottomrule
\end{tabular}
\end{table*}

Threshold diffusion and network effects motivate complementarity
\cite{granovetter1978threshold,katz1985network,farrell1985standardization};
submodular cover supplies the conditional charging argument
\cite{wolsey1982analysis}; and first-price pacing motivates the behavioral case
\cite{conitzer2022pacing,goke2022bidders}. Our contribution couples irreversible
institutional retirement with identity-targeted transfers in a composition-sensitive
feedback controller.

\section{Controlled Migration Model}\label{sec:model}
At each date the platform announces retirement and named offers. Accepted
agents enter, unpaid followers may join, and the next state records the
migrant set and retirement commitment.

There is a finite agent set $N$ and decision dates $t=0,\ldots,T-1$, followed by
terminal date $T$.  Migration and retirement are irreversible.  The public state
is
\[
s_t=(S_t,\bar\lambda_t,\mu_t),
\]
where $S_t\subseteq N$ records \emph{which} agents have migrated,
$\bar\lambda_t$ is the greatest legacy capacity still available, and $\mu_t$ is
a finite information/learning state. At a fixed date we write
$s=(S,\bar\lambda,\mu)$ to shorten notation. The feasible action
menu $\mathcal A(s)$ contains triples $a=(\lambda,\theta,A)$. The platform
chooses current legacy capacity $\lambda\leq\bar\lambda$, a destination-market
parameter $\theta$ from a finite menu, and a set $A\subseteq N\setminus S$
of agents to receive offers. In the running example, $\theta$ and $\mu$
are fixed, leaving retirement and named offers as the two decisions.

The finite-action model uses remaining legacy capacity $\lambda$; lower
$\lambda$ means more retirement. The continuous model uses cumulative
retirement intensity $x$ for the same lever; higher $x$ means more retirement.
If $b$ is last date's intensity and $\bar x$ is the maximum, irreversibility
gives $x\in[b,\bar x]$. In the general model, gains and payoffs may depend
on both $b$ and $x$.

\paragraph{Timing and continuation.}
After observing $s$, the platform announces the \emph{whole} action $a$.
Offered agents compare entering with waiting before any seed activates; accepted
seeds enter together, then other agents may follow in rounds. Backward
induction fixes the next-date policy before today's gains are evaluated.
For an interim migrant set $X$, an unmigrated agent's gain is join utility
minus wait utility before transfers. Here $u_i^1$ is the utility from joining the destination,
$u_i^0$ is the utility from waiting in the legacy mechanism, $c_i$ is the
switching cost, $\beta\in[0,1]$ discounts next-date utility, and
$\Delta V_i$ is the continuation difference defined below:
\begin{equation}\label{eq:gain}
\widetilde g_i(X;s,a)=u_i^1(X,\theta,\mu)-u_i^0(\lambda,\mu)-c_i
+\beta\Delta V_i(X;s,a).
\end{equation}
The first three terms measure the current advantage of moving; the last term
measures how moving now changes future utility.
For a possible post-response migrant set $Y$, let $V_i^+(Y;s,a)$ be agent
$i$'s expected next-date value under the selected future platform policy,
conditional on $Y$ and the current state--action pair. The continuation
difference compares joining and waiting under the same action:
\begin{equation}\label{eq:continuation}
\Delta V_i(X;s,a)=V^+_i(X\cup\{i\};s,a)-V^+_i(X;s,a).
\end{equation}
The two branches ask what happens next if $i$ joins now or waits now under
the announced action. The public-state kernel and selected
next-date feedback policy run from $Y$; the current seed-activation and closure
steps are not repeated. Thus the wait branch $Y=X$ can omit an offered $i$
while the join branch uses $Y=X\cup\{i\}$.

The transfer is evaluated before activation under the \emph{complete announced
action}, including its seed set:
\begin{equation}\label{eq:deficit}
d_i(s,a)=\bigl[-\widetilde g_i(S;s,a)\bigr]_+\quad(i\in A).
\end{equation}
At announcement this payment makes an offer weakly acceptable; ties favor
acceptance. Under complementarity it remains sufficient after other seeds enter.
Unseeded agents then take weakly profitable irreversible moves according to
the migration-closure rule below.
If $C(s,a)$ is the resulting
closure, then $S_{t+1}\supseteq C(s,a)$,
$\bar\lambda_{t+1}=\lambda$, and $\mu_{t+1}$ follows a finite kernel
$P(\cdot\mid s,a,C)$.  In the deterministic experiments, the first-coordinate
inclusion holds with equality.

\paragraph{Response assumptions.}
For each announced action, \emph{strategic complementarity} means
\[
X\subseteq Y,\ i\notin Y\quad\Longrightarrow\quad
\widetilde g_i(X;s,a)\leq\widetilde g_i(Y;s,a).
\]
Comparing two different actions requires comparing their gains pointwise;
complementarity here concerns a single announced action.

\paragraph{Platform control problem.}
Let $r(s,a)$ be the retirement cost,
$D(s,a)=\sum_{i\in A}d_i(s,a)$ the action-consistent seed bill,
$R$ the platform flow value, $H$ its terminal value, and $s'$ the next
public state. The platform value is
\begin{align}
W_t(s)=\max_{a\in\mathcal A(s)}\{&R(s,a,C(s,a))-r(s,a)-D(s,a) \notag\\
&+\beta\,\mathbb E[W_{t+1}(s')\mid s,a,C(s,a)]\},
\label{eq:bellman}
\end{align}
with $W_T=H$.  A fixed lexicographic rule resolves platform ties.  This defines
an exact finite controlled-response model: the platform chooses a feedback
action, and agents follow the declared synchronous response convention.

\begin{proposition}[Policy-consistent participant continuation]
\label{prop:participant-continuation}
Suppose participant flow and terminal utilities, the finite transition kernels,
the platform tie rule, and the synchronous response convention are fixed. Backward
induction jointly constructs the selected platform feedback action and participant
continuation values. Hence the $\Delta V_i$ in~\eqref{eq:gain} can be generated by
the same finite-horizon policy rather than supplied by an unrelated oracle.
\end{proposition}
\noindent At the terminal date participant values are given. At each earlier
date these values determine every fixed-action gain and closure; the platform
tie rule selects one Bellman maximizer, after which participant flow utility plus
expected selected-policy continuation defines the preceding values. This is a
consistency result for the controlled-response model. The appendix gives the
complete recursion. With continuous retirement, finite polyhedral,
piecewise-affine utilities and rewards and piecewise-constant public transition
kernels yield a finite affine gain complex by joint backward induction. A finite
face comparison checks the boundary attainment condition of
Theorem~\ref{thm:dynamic-breakpoint}.

\paragraph{Why identities remain.}
Equal adoption counts need not imply identical states: a migrated head advertiser
and a migrated tail advertiser can induce different bids, residual deficits,
and learning transitions.  A partition $N=\cup_kN_k$ is exchangeable only if
every within-type permutation preserves agents' primitives, feasible count
actions, gains/closures, rewards, transition laws, and terminal values.  Under
these explicit conditions, $\mu$ must itself be type-level invariant; otherwise
its permutation orbit is included in the quotient state. The joint-control section
then quotients migrant sets by $(|S\cap N_k|)_k$; otherwise the exact state remains
$S$.

\section{Continuation-Adjusted Migration Closure}\label{sec:closure}
Fix $(s,a)$ and let $S^0=S\cup A$ after all accepted seeds activate simultaneously. Define the action-specific progressive operator
\begin{equation}\label{eq:closure-operator}
F_{s,a}(X)=X\cup\{i\in N\setminus X\mid\widetilde g_i(X;s,a)\geq0\}.
\end{equation}
With $r$ indexing response rounds, synchronous iteration uses
$S^{r+1}=F_{s,a}(S^r)$; an asynchronous schedule examines one enabled agent at
a time. A schedule is \emph{fair} if every agent that remains eligible for
consideration is revisited. No migrated agent exits under either
representation. We denote the synchronous result by $C(s,a)$ and distinguish
paid seeds $A$ from organic adopters $C(s,a)\setminus(S\cup A)$. Under
complementarity, this result is the least stable set and is independent of fair
activation order.

\begin{figure}[!htb]
\small
\hrule\vspace{3pt}
\textbf{Synchronous response oracle $C(s,a)$}\par
\emph{Input:} state $s=(S,\bar\lambda,\mu)$ and feasible action
$a=(\lambda,\theta,A)$, with transfers derived by~\eqref{eq:deficit}.\par
1. Set $X\leftarrow S\cup A$ after checking that each offered seed accepts.\par
2. Form $E\leftarrow\{i\in N\setminus X\mid\widetilde g_i(X;s,a)\geq0\}$.\par
3. If $E=\varnothing$, return $X$; otherwise set $X\leftarrow X\cup E$
and repeat Step 2.\par
\emph{Output:} final migrants $X$, paid seeds $A$, organic adopters
$X\setminus(S\cup A)$, and activation layers.
\vspace{3pt}\hrule
\caption{The transition oracle used by both controllers. Synchronous layers define one response sequence; under complementarity, Theorem~\ref{thm:closure} shows that every fair sequential implementation reaches the same output.}
\label{alg:closure}
\end{figure}

\begin{theorem}[Closure structure]\label{thm:closure}
For a fixed state--action pair, if migration is irreversible and
$\widetilde g_i(\cdot;s,a)$ satisfies strategic complementarity, then:
(i) activation terminates after at most $|N\setminus S^0|$ successful moves;
and (ii) every fair activation order reaches the same least stable set
$C(s,a)$.  Moreover, consider two instances with initial sets $X^0\subseteq
Y^0$.  If their gains are pointwise ordered on ordered interim sets, then their
closures are ordered.
\end{theorem}
\noindent\emph{Proof idea.}
Irreversibility makes $F_{s,a}$ inflationary, while complementarity makes it
isotone.  Its increasing sequence stabilizes on the finite lattice.  Every
asynchronous iterate stays inside the synchronous least fixed point; fairness
eventually visits every agent in each synchronous activation layer, giving the
reverse inclusion.  For comparative statics, the stated pointwise ordering
couples the two iterations.  It applies to larger seed sets or stronger
retirement only when changing that control does not lower any relevant gain.

\begin{corollary}[Cascade accounting]\label{cor:cascade-accounting}
Under Theorem~\ref{thm:closure}, the final set and organic-adopter set are invariant to implementation order. Paying each $i\in A$ its pre-activation actual-action deficit~\eqref{eq:deficit} guarantees that offered agent's acceptance. Agents that become profitable after the accepted seeds activate enter without a transfer.
\end{corollary}
Thus spending is attributed to offered seeds rather than every eventual adopter.

In applications, gains are estimated. For every relevant $(i,X,s,a)$, let
$\ell_i(X;s,a)\leq\widetilde g_i(X;s,a)\leq u_i(X;s,a)$; widths may vary by
agent, composition, and action. Define $F^L$ and $F^U$ as in
Equation~\eqref{eq:closure-operator}, activating on $\ell_i\geq0$ and $u_i\geq0$,
and let their least closures be $C^L,C^U$.

\begin{theorem}[Heterogeneous interval closure]\label{thm:interval-closure}\label{thm:robust-closure}
If the lower, true, and upper fixed-action operators are isotone, then
$C^L(s,a)\subseteq C(s,a)\subseteq C^U(s,a)$. Equality of the endpoints
certifies the exact closure for every admissible isotone gain model within the intervals. The transfer
$[-\ell_i(S;s,a)]_+$ certifies seed $i$'s acceptance.
\end{theorem}
Uniform error bands are a special case; heterogeneous intervals can propagate
coefficient-level confidence regions.

This \emph{closure-to-decision} step certifies a control choice, not only a
transition. Let $\mathcal I(s,a)$ contain the sets $X$ satisfying
$C^L(s,a)\subseteq X\subseteq C^U(s,a)$. Fix the interval-safe seed bill
\[
\bar D(s,a)=\sum_{i\in A}[-\ell_i(S;s,a)]_+,
\]
and set $G(s,a,X)=R(s,a,X)-r(s,a)-\bar D(s,a)$. Recursively define
the expectations below conditional on $(s,a,X)$:
\begin{align}
\underline Q_t(s,a)&=\min_{X\in\mathcal I(s,a)}
 \bigl\{G(s,a,X)+\beta\mathbb E[\underline W_{t+1}(s')]\bigr\},\notag\\
\overline Q_t(s,a)&=\max_{X\in\mathcal I(s,a)}
 \bigl\{G(s,a,X)+\beta\mathbb E[\overline W_{t+1}(s')]\bigr\},\label{eq:bellman-envelope}\\
\underline W_t(s)&=\max_a\underline Q_t(s,a),\qquad
\overline W_t(s)=\max_a\overline Q_t(s,a).\notag
\end{align}

\begin{theorem}[Closure-to-decision certificate]\label{thm:decision-certificate}
Under rectangular state--action gain intervals and known reward/transition
conditional on $X$, every admissible model's optimal value under interval-safe
offers lies in $[\underline W_t,\overline W_t]$. If
$\underline Q_t(s,a^*)\geq\max_{a\neq a^*}\overline Q_t(s,a)$, then $a^*$ is
optimal for every model in the interval family.
\end{theorem}
Rectangularization can be conservative. When dominance fails, envelope width and
$C^U\setminus C^L$ identify unresolved value and response ambiguity.

\paragraph{Distinct structural conditions.}
Complementarity makes the closure independent of activation order. Submodularity
supports the greedy guarantee and is a separate condition: an organic agent
that activates only after two seeds creates increasing returns even under
complementary gains. The appendix gives explicit examples of both properties.

\section{Joint and Dynamic Control}\label{sec:control}
Fixing a destination parameter $\theta$, write
\begin{equation}\label{eq:action-seed-cost}
D_s(\lambda,A)=\sum_{i\in A}
 \bigl[-\widetilde g_i(S;s,(\lambda,\theta,A))\bigr]_+ .
\end{equation}
Write $r_s(\lambda)$ for the retirement cost at level $\lambda$. For a
monotone target statistic $\Phi$ and threshold $Q$, the one-period problem is
\begin{equation}\label{eq:joint-cover}
\min_{\lambda,A}\ r_s(\lambda)+D_s(\lambda,A)
\quad\text{s.t.}\quad \Phi(C(s,(\lambda,\theta,A)))\geq Q .
\end{equation}
Thus, the proposed set affects both the closure and its own transfer bill. Retirement
weakens the common outside option; a seed changes one constraint and possibly the
destination composition. Optimizing either lever in isolation misses this incidence.

\begin{theorem}[Hardness and same-instance separation]\label{thm:separation}
Problem~\eqref{eq:joint-cover} is NP-hard, even with complementary gains. Moreover,
for every $k\geq2$, one $k$-agent instance has joint optimum $2$, seed-only optimum
$2k$, and retirement-only optimum $2k$ for the full-adoption target.
\end{theorem}
\noindent\emph{Construction.}
Weighted set cover with selectable-set weights $w_j$ embeds by making each set
a seed and each universe element an organic follower; direct seeding of an element costs
$M=1+\sum_jw_j$, so every optimum uses selectors. For the simultaneous gap, use
one leader and $k-1$ followers, and retained, partial, and full retirement levels.
The leader's deficits are $2k,1,0$ across these levels. Each follower has deficit
$2k$ unless either the leader has migrated or retirement is full. Retirement costs
are $0,1,2k$. Joint control partially retires and seeds the leader for total cost
$2$; retaining the incumbent and seeding the leader costs $2k$; without seeds only
full retirement reaches the target, also for $2k$. All gains are monotone in the
migrant set. Full reductions and lower bounds are in the appendix.

The public lever need not be placed on an arbitrary grid. Let $x\in[0,\bar x]$
measure retirement intensity and, for a fixed seed set $A$, suppose
$\widetilde g_i(X;x,A)=h_i(X;A)+q_i x$ with $q_i>0$ and complementary $h_i$.
Let retirement cost be continuous piecewise linear and retain the actual-action
seed bill $D_A(x)=\sum_{i\in A}[-h_i(S;A)-q_i x]_+$.
Slopes may differ by agent; the restriction is that one agent's marginal response
to $x$ does not change with composition.

\begin{theorem}[Continuous-retirement breakpoint reduction]\label{thm:breakpoint}
For any fixed $A$ and monotone target $\Phi$, the target-reaching intensities are
either empty or an interval $[x_A,\bar x]$. A cascade-event sweep computes $x_A$
in at most $|N\setminus(S\cup A)|$ closure expansions. Moreover, an exact minimizer
of $r(x)+D_A(x)$ over this interval occurs at $x_A$, a kink of $r$, a zero-deficit
kink $-h_i(S;A)/q_i$ for some $i\in A$, or $\bar x$. Thus enumerating seed sets
and only these endogenous breakpoints solves continuous joint cover exactly,
without discretization error.
\end{theorem}
The sweep advances to the next enabling event and closes the resulting cascade.
Between events feasibility is fixed and cost is linear, so no strict interior
optimum exists. Declared monotone piecewise-affine responses add only their finite
kinks. Enumerating $A$ remains exponential; the reduction removes discretization
of the public lever, not seed selection.

\paragraph{Exact versus scalable one-period control.}
Let $\Lambda$ be the finite menu of legacy-capacity levels. The exact oracle
enumerates every feasible action, evaluates its
action-specific transfers and least closure, and applies a fixed tie rule; it requires
$|\Lambda|2^{|N\setminus S|}$ closure evaluations for fixed $\theta$. Our scalable
oracle enumerates legacy levels. It first takes a seed that improves the target
while reducing total action cost, if one exists; otherwise it uses capped
marginal target gain per incremental \emph{actual-action} cost. This remains a useful, auditable heuristic in the
general model. Its ratio requires a stricter cost structure.

For a positive integer target $Q$, the appendix proves a feasible
$(1+\ln Q)$ approximation when the closure statistic is nonnegative and
integer-valued, its baseline-adjusted value is monotone and submodular, and
seed costs are nonnegative, modular,
and co-seed independent; and retirement cost is nonnegative. These
conditions are stronger than complementarity. With general complementary gains,
the same rule is a heuristic.

\paragraph{Grid-free dynamic control.}
Today's retirement changes both current migration and tomorrow's options.
In Figure~\ref{fig:overview}, offer agent 0 today. For $2/5\leq x\leq3/5$,
keep $x$ tomorrow and pay agent 1 only if $x<9/20$; its entry activates agent 2.
The resulting net value is
\[
5+\tfrac1{10}-\tfrac{17}{10}x-(\tfrac35-x)
 -(\tfrac9{20}-x)_+.
\]
The value rises at slope $.30$ below $9/20$ and falls at slope $-.70$ above
it. At $x=9/20$ it is $4.185$. Optimizing the other seven first-date offer
sets gives at most $4.085$ (by delaying agent 0's offer). The $.10$ gap is
the first-date value of agent 0's early entry; the appendix enumerates
all eight sets. Thus agent 1's \emph{next-date} entry threshold is the
globally optimal first-date retirement level, although agent 1 waits today.
Write $b$ for retirement already committed and choose $x\in[b,\bar x]$.
Backward induction treats each breakpoint in tomorrow's value as a candidate
for today's retirement choice. With finitely many affine regions in $(b,x)$,
the next result finds an exact optimum on one of their event boundaries.

\begin{theorem}[Polyhedral dynamic breakpoint recursion]
\label{thm:dynamic-breakpoint}
Let the public state be $(z,b)$, where finite $z$ collects migrant identities
and other discrete state. Let $a$ collect the discrete choices, including offers,
and choose $x\in[b,\bar x]$, which becomes the successor's inherited commitment.
For each $(t,z,a)$, suppose finitely many affine
boundaries partition
$\mathcal D=\{(b,x):0\leq b\leq x\leq\bar x\}$ into convex polygonal cells.
Gains, stage payoffs, and event locations may directly depend on $(b,x)$.
Within each cell, the least closure is fixed, stage payoff minus the seed bill is
affine in $(b,x)$, transition probabilities are constant, and refinement by
successor-value breakpoints makes continuation affine. Suppose gains are
complementary in migrants, terminal value is piecewise affine in $b$, and every
fixed-action backup is upper semicontinuous on every declared boundary. Then
$W_t(z,b)$ is piecewise affine. For fixed $b$, an exact action is attained at
$x=b$, $x=\bar x$, or an intersection of the vertical fiber with a declared
polyhedral-event boundary. Exact backward event propagation therefore requires
no exogenous retirement grid.
\end{theorem}
\noindent\emph{Proof idea.}
Intersect one cell with the vertical fiber at $b$. Its feasible intensities form
a closed interval whose endpoints are affine in $b$ between polygon vertices.
An affine backup is maximized at a fiber endpoint. Each endpoint therefore induces
an affine value--intensity candidate on the cell's $b$-projection; their finite,
tie-broken upper envelope is piecewise affine. Refining predecessor cells by its
breakpoints closes backward induction. Upper semicontinuity ensures every
one-sided supremum is attained. The appendix gives the polygon--fiber induction,
boundary ownership, and complexity.

\paragraph{Exact construction.}
For each date, finite public state, and discrete action, the algorithm starts from
the triangle $0\leq b\leq x\leq\bar x$. It splits this triangle by every declared
gain-zero, response, transfer, payoff, and transition line, and by $x=\xi$ for
every reachable successor platform-value breakpoint $\xi$. When gains use
policy-consistent participant continuation, it also splits at successor
participant-value breakpoints before locating gain-zero lines. On each resulting cell it
computes least closure, verifies that event signs are constant, and combines stage
payoff, actual-action transfers, constant transition weights, and selected
successor segments into one affine backup. It rejects gaps, positive-area overlaps,
and boundary values below adjacent one-sided limits. Each nonvertical polygon edge
has $x=p+qb$ on an interval. Substitution turns its backup into an affine
value--intensity segment. Vertical edges and isolated vertices contribute their
endpoint values at the corresponding inherited commitment. The tie-broken upper envelope returns the exact feedback
policy with action and event provenance. Rational arithmetic makes topology and
crossings exact. If $C_{tza}$ is the number of refined cells and $E_{tza}$ their
total nonvertical edges, work is linear in their enumeration plus envelope
construction and closure calls. This is polynomial in the \emph{explicit} complex,
whose size may itself be exponential in primitive menus or seed sets.

\begin{corollary}[Separable inherited accounting]
\label{cor:separable-dynamic}
The separable case in which inherited $b$ enters only through $x\geq b$ and an
action-independent piecewise-affine accounting term is a special case: primitive
events are independent of $b$ (horizontal in the $(b,x)$ diagram), and the same
backward candidate rule is exact.
\end{corollary}
Inherited commitment may change gains and payoffs directly. Exact control
enumerates a finite event complex and seed menu; the appendix gives boundary
examples that explain why attained values matter.

\paragraph{Strictness and backward propagation.}
Direct inherited-state effects create sloped event lines. A fixed-action backup
equal to $x$ below $x=(1+b)/2$ and to $1+b-x$ above it has the unique optimum
$x^*(b)=(1+b)/2$. This event depends on $b$ and cannot be represented by
action-independent inherited accounting plus $x$-only events. The three-agent
case supplies the separate backward-propagation witness: date-0 retirement
stops at agent 1's date-1 threshold. The appendix proves both event claims
and gives a boundary-attainment witness.

Under the model's exchangeability conditions, exact aggregation
reduces migrant state losslessly from $2^n$ sets to
$\prod_k(|N_k|+1)$ type-count states; it is separate from the polyhedral result.

These results link assumptions to control guarantees: complementarity gives a
canonical response, finite events give exact control, submodularity with modular
costs supports a logarithmic oracle, and exchangeability permits lossless
compression.

\section{First-Price Advertising Instantiation}\label{sec:ads}
In this real-time bidding (RTB) setting, the incumbent is a waterfall-like
priority channel; the destination is a
unified first-price pool. Migration makes an advertiser eligible for the new
pool and incurs integration costs for bidding, pacing, and reporting. Head
and long-tail types differ in values, costs, and adaptation speeds; the
controller chooses named targets from either type.

\paragraph{Destination market.}
In each new-pool impression, migrated advertiser $i$ draws value $v_i$, selects a multiplier $m_i$ from a finite grid $\mathcal M$, and bids $b_i=m_iv_i$. The highest eligible bid weakly above the reserve wins; ties go to the lowest fixed identifier, and the winner pays \emph{its own bid}. Thus, realized platform revenue is $b_i$, not the second-highest bid. The legacy channel serves a capacity-limited priority list and yields a composition- and capacity-dependent outside option for agents that have not migrated.

\paragraph{Behavioral learning oracle.}
Each destination bidder uses EXP3, an exponential-weight bandit algorithm,
over $\mathcal M$. Let $w_{im}$ be its weight
on multiplier $m$, $K=|\mathcal M|$, $q_{im}$ its sampling probability,
$\gamma$ its exploration rate, $\eta$ its learning rate, and $\hat r_{im}$ its
probability-adjusted clipped utility. The update is
\begin{align*}
q_{im}&=(1-\gamma)\frac{w_{im}}{\sum_{m'}w_{im'}}+\frac{\gamma}{K},\\
\log w_{im}&\leftarrow\log w_{im}+\frac{\eta\hat r_{im}}{K}.
\end{align*}
The public state $\mu$ indexes warm-up adaptation. Each market query starts
EXP3 with equal weights and runs $4\mu$ warm-up impressions before evaluation;
the weights themselves are not carried between controller dates. A seeded Monte Carlo
oracle uses $S_H$ and $S_L$ for the head and long-tail migrants in $S$ and maps
$(|S_H|,|S_L|,\lambda,\mu)$ to revenue, per-type utility, uncertainty,
and the next public learning state; full parameters and replay traces are in the
appendix and artifact.

For advertiser $i$, $\tau(i)\in\{H,L\}$ denotes its type. The market oracle
supplies destination utility $U^D_{\tau(i)}$ and legacy utility
$U^L_{\tau(i)}$; $c_{\tau(i)}$ is the integration cost. Let $h(S)$ indicate
that $S$ contains a head bidder, and let $\kappa$ scale an external
coordination benefit. The gain used by the closure is
\begin{align}\label{eq:advertising-gain}
 g_i^{\rm ad}(S;s,a)=&\ U^D_{\tau(i)}(S\cup\{i\},\lambda,\mu)
-U^L_{\tau(i)}(S,\lambda,\mu)\notag\\
&-c_{\tau(i)}-0.8\lambda+\kappa h(S)\notag\\
&+\beta\Delta V_i(S;s,a).
\end{align}
We set $c_H=1.5,c_L=.8$ and baseline $\kappa=8.5$. Actions select
$\lambda\in\{0,1,2\}$ and either no seed or one eligible named advertiser;
the retirement cost $r$ is $(10,1,0)$ at these three levels, respectively.
In~\eqref{eq:bellman}, $R$ is gross split-market revenue; $r$ and $D$ are
deducted once to obtain net stage reward. Terminal reward is twice final
revenue. Within-type exchangeability makes count-state planning exact for
this no-offer or one-offer menu. The appendix lists all parameters.

The advertising controller uses simultaneous response rounds to turn estimated
bidding utilities into a migration transition. Auction competition can make these
gains nonmonotone in the migrant set. The order-independence result of
Theorem~\ref{thm:closure} applies to this oracle when its gains satisfy the stated
complementarity condition. The experiment uses the declared synchronous protocol
and own-bid revenue accounting.

\section{Experiments}\label{sec:experiments}
The experiments use two scales for different questions. Exact, identity-resolved
instances with two to eight agents check the predicted cascades and future
retirement boundaries; a six-agent control benchmark isolates boundary
propagation. Ten-agent heterogeneous networks test the value of joint
intervention and gain-interval certificates. First-price markets with up to
5,137 advertisers test composition-sensitive migration using simulated bidder
values and iPinYou-derived opportunity-price variation.

\paragraph{Protocol.}
Paired graph and advertising studies use 16 fixed seeds, common randomness
across policies, and paired 95\% Student-$t$ confidence intervals (CIs). The persistent-migration
checks use exact rational arithmetic.
Value includes flow and terminal reward net of transfers and retirement;
organic share is the fraction of new migrants who enter without payment.
Full adoption means that every participant has migrated.
The appendix lists configurations and per-instance
results. Runs used Python 3.13.5, NumPy 2.2.6, and SciPy 1.15.3 on Linux 5.15
with an Intel Xeon Platinum 8358P.

\paragraph{Random heterogeneous networks.}
Each ten-agent instance is a shuffled two-block weighted graph with heterogeneous
thresholds and complementary positive edges, three retirement levels, and horizon
four. The platform earns most value at the terminal date. Exact dynamic,
seed-only, retirement-only, and a myopic policy that optimizes only current
reward enumerate every seed subset. The receding greedy policy reruns the
one-period heuristic after each observed transition.
The appendix gives the generator.

\begin{table*}[t]
\centering\small
\begin{minipage}[t]{0.49\textwidth}
\centering
\caption{Random networks, 16 paired graphs. $\Delta$ is dynamic joint minus the
listed policy; intervals are paired Student-$t$ 95\% CIs.}
\label{tab:network}
\resizebox{\linewidth}{!}{%
\begin{tabular}{lrrrr}
\toprule
Policy & Value & Paired $\Delta$ & Cost & Final adoption \\
\midrule
Greedy receding & 14.79$\pm$1.01 & 1.60$\pm$0.86 & 1.77 & 0.91 \\
Dynamic joint & 16.39$\pm$0.21 & 0.00$\pm$0.00 & 1.67 & 1.00 \\
Myopic joint & 0.00$\pm$0.00 & 16.39$\pm$0.21 & 0.00 & 0.00 \\
Retirement only & 12.15$\pm$0.00 & 4.24$\pm$0.21 & 6.00 & 1.00 \\
Seed only & 11.28$\pm$0.86 & 5.11$\pm$0.70 & 6.51 & 1.00 \\
\bottomrule
\end{tabular}

}
\end{minipage}\hfill
\begin{minipage}[t]{0.49\textwidth}
\centering
\caption{Gain-interval audit on the same graphs. Closure cert.: exact-closure
rate; Ambig.: unresolved agents; Action cert.: one lower backup beats all
rival uppers; Width: backup interval.}
\label{tab:robustness}
\resizebox{\linewidth}{!}{%
\begin{tabular}{rrrrrr}
\toprule
Samples & Radius & Closure cert. & Ambig. & Action cert. & Width \\
\midrule
8 & 0.340 & 67.8\% & 2.68 & 0.0\% & 4.27 \\
32 & 0.170 & 68.7\% & 2.56 & 0.0\% & 4.40 \\
128 & 0.085 & 73.7\% & 1.78 & 6.2\% & 2.17 \\
512 & 0.042 & 80.6\% & 1.11 & 50.0\% & 1.17 \\
\bottomrule
\end{tabular}

}
\end{minipage}
\end{table*}

Table~\ref{tab:network} shows dynamic joint control reaching full adoption
with value $16.39\pm.21$. Its paired advantage is $4.24\pm.21$ over
retirement-only, $5.11\pm.70$ over exact seed-only, and $1.60\pm.86$
over greedy receding; every interval excludes zero. Full-action myopic
control earns zero because it optimizes current reward while most value
arrives at the terminal date. Dynamic control spends $1.67$ versus $6.00$
and $6.51$, with 80.0\% organic adoption. A matched $2\times2$ sensitivity
in the appendix confirms the role of delayed payoff in this foresight gap.

\paragraph{Inherited-state polyhedral control.}
To isolate backward event propagation, the continuous-control benchmark carries
retirement commitment and public phase across three dates while recomputing
adoption from current offers at each date. It uses 16 predeclared rational
six-agent threshold instances and all $2^6=64$ seed subsets per decision; the
persistent-migration studies below carry adopter identities across dates. Each migrant
raises other agents' gains by $.05$; thresholds differ, and inherited $b$
shifts both gains and payoff.
We compare the exact polygon--fiber controller with retirement grids $.25$, $.10$,
and $.05$, a comparator that keeps current cascade, transfer, and payoff events
but omits propagated value boundaries, and a paired ablation
that deletes direct $b$ coefficients. All methods share the same instance,
seed menu, objective, and tie rule; each grid solves its own finite-horizon
dynamic program.

\begin{table}[t]
\centering\small
\caption{Six-agent reset-adoption event benchmark (three periods, 16 paired instances). Regret:
exact minus comparator, paired 95\% CI. Future event: share of chosen actions
at a propagated boundary; Changed: initial-action difference. Work: geometric candidates for exact
control, grid actions for grids (different operations).}
\label{tab:polyhedral-dynamic}
\resizebox{\linewidth}{!}{\begin{tabular}{lrrrr}
\toprule
Policy & Regret & Future event & Changed & Work \\
\midrule
Exact polyhedral & 0.000$\pm$0.000 & 100\% & 0\% & 3158 \\
Grid $0.25$ & 0.045$\pm$0.002 & 0\% & 100\% & 2240 \\
Grid $0.10$ & 0.014$\pm$0.003 & 0\% & 100\% & 9152 \\
Grid $0.05$ & 0.011$\pm$0.002 & 0\% & 100\% & 30912 \\
No propagated events & 0.078$\pm$0.003 & 0\% & 100\% & 238 \\
No direct $b$ effect & 0.016$\pm$0.001 & 0\% & 100\% & 3076 \\
\bottomrule
\end{tabular}
}
\end{table}

In Table~\ref{tab:polyhedral-dynamic}, ``Future event'' classifies the chosen
intensity, while regret compares policy values. Exact control selects a
propagated boundary in 16/16 runs. Every grid has positive regret
in 16/16 runs, including $.0114\pm.0019$ at width $.05$. Removing propagated
events loses $.0778\pm.0027$ in every run; removing direct inherited-state effects
changes every initial action and loses $.0156\pm.0005$ when that action is evaluated
in the original model. Exact control evaluates 3,158 geometric candidates on
average; the $.05$ grid evaluates 30,912 actions, a different work unit.
The next benchmarks carry migrant identities forward and test future
boundaries under irreversible adoption.

\paragraph{Persistent-migration examples.} Exact two- and three-agent cases
keep migrant identities under continuous retirement. In both, the platform
offers agent 0 at $x=.45$ today; agent 1 enters for free tomorrow, and in the
three-agent case activates agent 2 for free. Joint value is $4.185$, versus
$4.08$ with retirement alone and $3.05$ with offers alone in the three-agent
case. Sixteen exact perturbations of the two-agent case retain its joint
choice; in that family, joint value exceeds each single-lever optimum by at
least $.03$ and $.035$, respectively. The appendix enumerates every action
and event.

\paragraph{Larger persistent-migration benchmark.}
We also solve 16 three-date instances each with six and eight agents,
continuous retirement, inherited migrant identities, and two interacting
migration branches. The six-agent menu includes every seed subset; the
eight-agent menu includes every subset of size at most two. The appendix
gives the exact event-completeness argument, generator, and paired results.
Joint control beats retirement alone by $.038\pm.018$ and $.063\pm.023$ at
six and eight agents, and beats offers alone by $2.383\pm.029$ and
$5.912\pm.051$. In all 32 instances, the first retirement level is a
future-only migration event. Mean organic shares are 89.6\% and 88.3\%; a
$.05$ retirement grid loses $.021\pm.010$ and $.019\pm.010$.

\paragraph{Combined migration and inherited events.}
We add an inherited-retirement gain term $-0.2b$, where $b$ is prior
retirement, to four- and six-agent persistent networks. Exact control
selects a future-created first boundary and a later sloped activation line
in 12/16 and 11/16 instances, respectively. At both sizes, paired mean
gaps over retirement-only, offers-only, and a $.05$ grid have positive
95\% CIs; the appendix gives the paths.

\paragraph{Statistical one-step certificates.}
On a 34--35-action menu, simultaneous intervals estimate thresholds and
edges. As samples per coefficient rise from 8 to 512,
Table~\ref{tab:robustness} shows exact-closure certification rising from
67.8\% to 80.6\%, action certification from 0\% to 50.0\%, and backup
width falling from 4.27 to 1.17. All coefficient bands cover their generators.

\paragraph{First-price advertising.}
With eight head and 32 tail advertisers, joint value is $26.19\pm.36$,
versus $21.97\pm.49$ with offers alone and $21.64\pm.19$ with retirement
alone; 97.5\% of adopters enter organically. Setting the external
coordination benefit $\kappa$ to zero lowers final adoption from full
coverage to 51.6\%. The auction oracle determines composition-dependent
bids, payments, and utilities.

At 40, 80, and 160 advertisers, joint-over-offer gaps are $3.65$--$3.99$;
joint-over-retirement gaps are $5.72$--$6.55$. With opportunity-price
frequencies from two iPinYou exchanges~\cite{liao2014ipinyou}, independent
replay at 80 and 160 advertisers yields positive paired 95\% CIs for all
eight policy gaps. At 2,417 and 5,137 advertisers, the old channel serves
at most two per opportunity; each selected path is replayed on four new
auction streams. Across these sizes and exchanges, joint control gains
$2.67$--$3.79$ over offers alone and $7.96$--$10.00$ over retirement
alone, with all eight paired 95\% CIs positive. Final joint adoption
averages 98.1\%--100\%. Four changes to coordination, head share, niche
traffic, and switching cost retain positive gaps (largest Holm-adjusted
$p=3.01\times10^{-4}$).

\section{Implications for Control}\label{sec:discussion}
Gain intervals turn uncertain adoption into action-level decisions. For a
monotone target $\Phi$, Theorem~\ref{thm:robust-closure} certifies feasibility
when $\Phi(C^L)\geq Q$ and infeasibility when $\Phi(C^U)<Q$; equal closures
identify the paid-to-organic cascade. When the closures differ,
Theorem~\ref{thm:decision-certificate} tests whether the uncertainty changes
the chosen action. Early uncertain thresholds merit measurement because they
can alter downstream moves.

\section{Conclusion}
Mechanism migration is a sequence of decisions while the old option remains
active. Retiring it changes every waiter's incentive and the payment needed
to recruit a named agent. One paid entrant can then start unpaid adoption;
in a $k$-agent instance, joint control costs a factor $k$ less than either
single-lever policy.

This planning problem has a precise response and control structure:
complementary gains give an order-independent migration closure, while
finite affine events and attained boundary values let the polyhedral
recursion carry future thresholds backward to an exact feedback policy.
Gain intervals certify closures or decisions under lower-bound payments;
exchangeability permits lossless count-state aggregation.

Exact persistent-migration cases verify the future threshold; ten-agent
networks and first-price markets with up to 5,137 advertisers test joint
control at larger scales.

\bibliographystyle{plainnat}\bibliography{references}

\begin{thebibliography}{29}
\providecommand{\natexlab}[1]{#1}
\providecommand{\url}[1]{\texttt{#1}}
\expandafter\ifx\csname urlstyle\endcsname\relax
  \providecommand{\doi}[1]{doi: #1}\else
  \providecommand{\doi}{doi: \begingroup \urlstyle{rm}\Url}\fi

\bibitem[Athey and Segal(2013)]{athey2013efficient}
Susan Athey and Ilya Segal.
\newblock An efficient dynamic mechanism.
\newblock \emph{Econometrica}, 81\penalty0 (6):\penalty0 2463--2485, 2013.

\bibitem[Behzadian et~al.(2021)Behzadian, Hasan~Russel, Petrik, and
  Ho]{behzadian2021percentile}
Bahram Behzadian, Reazul Hasan~Russel, Marek Petrik, and Chin~Pang Ho.
\newblock Optimizing percentile criterion using robust mdps.
\newblock In \emph{Proceedings of the 24th International Conference on
  Artificial Intelligence and Statistics}, volume 130 of \emph{Proceedings of
  Machine Learning Research}, pages 1009--1017, 2021.

\bibitem[Bester and Strausz(2001)]{bester2001contracting}
Helmut Bester and Roland Strausz.
\newblock Contracting with imperfect commitment and the revelation principle.
\newblock \emph{Econometrica}, 69\penalty0 (4):\penalty0 1077--1098, 2001.

\bibitem[Biglaiser et~al.(2022)Biglaiser, Cr{\'e}mer, and
  Veiga]{biglaiser2022migrating}
Gary Biglaiser, Jacques Cr{\'e}mer, and Andr{\'e} Veiga.
\newblock Should i stay or should i go? migrating away from an incumbent
  platform.
\newblock \emph{RAND Journal of Economics}, 53\penalty0 (3):\penalty0 453--483,
  2022.
\newblock \doi{10.1111/1756-2171.12418}.

\bibitem[Conitzer et~al.(2022)Conitzer, Kroer, Panigrahi, Sodomka, Stier-Moses,
  and Wilkens]{conitzer2022pacing}
Vincent Conitzer, Christian Kroer, Debmalya Panigrahi, Eric Sodomka,
  Nicol{\'a}s~E. Stier-Moses, and Chris Wilkens.
\newblock Pacing equilibrium in first-price auction markets.
\newblock \emph{Management Science}, 68\penalty0 (12):\penalty0 8515--8535,
  2022.

\bibitem[Demaine et~al.(2014)Demaine, Hajiaghayi, Mahini, Malec, Raghavan,
  Sawant, and Zadimoghaddam]{demaine2014partial}
Erik~D. Demaine, MohammadTaghi Hajiaghayi, Hamid Mahini, David~L. Malec,
  S.~Raghavan, Anshul Sawant, and Morteza Zadimoghaddam.
\newblock How to influence people with partial incentives.
\newblock In \emph{Proceedings of the 23rd International Conference on World
  Wide Web}, pages 937--948, 2014.
\newblock \doi{10.1145/2566486.2568039}.

\bibitem[Farrell and Saloner(1985)]{farrell1985standardization}
Joseph Farrell and Garth Saloner.
\newblock Standardization, compatibility, and innovation.
\newblock \emph{RAND Journal of Economics}, 16\penalty0 (1):\penalty0 70--83,
  1985.

\bibitem[Galeotti et~al.(2020)Galeotti, Golub, and
  Goyal]{galeotti2020targeting}
Andrea Galeotti, Benjamin Golub, and Sanjeev Goyal.
\newblock Targeting interventions in networks.
\newblock \emph{Econometrica}, 88\penalty0 (6):\penalty0 2445--2471, 2020.
\newblock \doi{10.3982/ECTA16173}.

\bibitem[Goke et~al.(2022)Goke, Weintraub, Mastromonaco, and
  Seljan]{goke2022bidders}
Shumpei Goke, Gabriel~Y. Weintraub, Ralph Mastromonaco, and Scott Seljan.
\newblock Bidders' responses to auction format change in internet display
  advertising auctions.
\newblock In \emph{Proceedings of the 23rd ACM Conference on Economics and
  Computation}, 2022.

\bibitem[{Google Ad Manager}(2019)]{google2019firstprice}
{Google Ad Manager}.
\newblock An update on first price auctions for google ad manager.
\newblock
  \url{https://blog.google/products/admanager/update-first-price-auctions-google-ad-manager/},
  2019.

\bibitem[Goyal et~al.(2013)Goyal, Bonchi, Lakshmanan, and
  Venkatasubramanian]{goyal2013minimizing}
Amit Goyal, Francesco Bonchi, Laks V.~S. Lakshmanan, and Suresh
  Venkatasubramanian.
\newblock On minimizing budget and time in influence propagation over social
  networks.
\newblock \emph{Social Network Analysis and Mining}, 3\penalty0 (2):\penalty0
  179--192, 2013.
\newblock \doi{10.1007/s13278-012-0062-z}.

\bibitem[Granovetter(1978)]{granovetter1978threshold}
Mark Granovetter.
\newblock Threshold models of collective behavior.
\newblock \emph{American Journal of Sociology}, 83\penalty0 (6):\penalty0
  1420--1443, 1978.

\bibitem[He and Kempe(2016)]{he2016robust}
Xinran He and David Kempe.
\newblock Robust influence maximization.
\newblock In \emph{Proceedings of the 22nd ACM SIGKDD International Conference
  on Knowledge Discovery and Data Mining}, pages 885--894, 2016.
\newblock \doi{10.1145/2939672.2939760}.

\bibitem[Jeong et~al.(2021)Jeong, Jaggi, and Sanner]{jeong2021symbolic}
Jihwan Jeong, Parth Jaggi, and Scott Sanner.
\newblock Symbolic dynamic programming for continuous state {MDP}s with linear
  program transitions.
\newblock In \emph{Proceedings of the Thirtieth International Joint Conference
  on Artificial Intelligence}, pages 4083--4089, 2021.
\newblock \doi{10.24963/ijcai.2021/562}.

\bibitem[Katz and Shapiro(1985)]{katz1985network}
Michael~L. Katz and Carl Shapiro.
\newblock Network externalities, competition, and compatibility.
\newblock \emph{American Economic Review}, 75\penalty0 (3):\penalty0 424--440,
  1985.

\bibitem[Kempe et~al.(2003)Kempe, Kleinberg, and Tardos]{kempe2003maximizing}
David Kempe, Jon Kleinberg, and {\'E}va Tardos.
\newblock Maximizing the spread of influence through a social network.
\newblock In \emph{Proceedings of the Ninth ACM SIGKDD International Conference
  on Knowledge Discovery and Data Mining}, pages 137--146, 2003.
\newblock \doi{10.1145/956750.956769}.

\bibitem[Kor et~al.(2025)Kor, Liu, Zenou, and Zhou]{kor2025joint}
Ryan Kor, Yi~Liu, Yves Zenou, and Junjie Zhou.
\newblock Welfare and distributional effects of joint intervention in networks.
\newblock \emph{Journal of Economic Theory}, 230:\penalty0 106109, 2025.
\newblock \doi{10.1016/j.jet.2025.106109}.

\bibitem[Langer and Lemoine(2022)]{langer2022subsidies}
Ashley Langer and Derek Lemoine.
\newblock Designing dynamic subsidies to spur adoption of new technologies.
\newblock \emph{Journal of the Association of Environmental and Resource
  Economists}, 9\penalty0 (6):\penalty0 1197--1234, 2022.
\newblock \doi{10.1086/719949}.

\bibitem[Liao et~al.(2014)Liao, Peng, Liu, and Shen]{liao2014ipinyou}
Hairen Liao, Lingxiao Peng, Zhenchuan Liu, and Xuehua Shen.
\newblock {iPinYou} global {RTB} bidding algorithm competition dataset.
\newblock In \emph{Proceedings of the Eighth International Workshop on Data
  Mining for Online Advertising}, 2014.
\newblock \doi{10.1145/2648584.2648590}.

\bibitem[Qin et~al.(2017)Qin, Yuan, and Wang]{qin2017segmentation}
Rui Qin, Yong Yuan, and Fei-Yue Wang.
\newblock Exploring the optimal granularity for market segmentation in rtb
  advertising via computational experiment approach.
\newblock \emph{Electronic Commerce Research and Applications}, 24:\penalty0
  68--83, 2017.
\newblock \doi{10.1016/j.elerap.2017.07.001}.

\bibitem[S{\'a}kovics and Steiner(2012)]{sakovics2012who}
J{\'o}zsef S{\'a}kovics and Jakub Steiner.
\newblock Who matters in coordination problems?
\newblock \emph{American Economic Review}, 102\penalty0 (7):\penalty0
  3439--3461, 2012.
\newblock \doi{10.1257/aer.102.7.3439}.

\bibitem[Skreta(2006)]{skreta2006sequentially}
Vasiliki Skreta.
\newblock Sequentially optimal mechanisms.
\newblock \emph{Review of Economic Studies}, 73\penalty0 (4):\penalty0
  1085--1111, 2006.

\bibitem[Siciliani and Giovannetti(2019)]{siciliani2019switching}
Paolo Siciliani and Emanuele Giovannetti.
\newblock Platform competition and incumbency advantage under heterogeneous
  switching cost: Exploring the impact of data portability.
\newblock Staff Working Paper 839, Bank of England, 2019.

\bibitem[Tang and Yuan(2021)]{tang2021adaptive}
Shaojie Tang and Jing Yuan.
\newblock Adaptive cascade submodular maximization.
\newblock In \emph{Proceedings of the 20th International Conference on
  Autonomous Agents and Multiagent Systems}, pages 1299--1307, 2021.

\bibitem[Wilder et~al.(2017)Wilder, Yadav, Immorlica, Rice, and
  Tambe]{wilder2017uncharted}
Bryan Wilder, Amulya Yadav, Nicole Immorlica, Eric Rice, and Milind Tambe.
\newblock Uncharted but not uninfluenced: Influence maximization with an
  uncertain network.
\newblock In \emph{Proceedings of the 16th Conference on Autonomous Agents and
  MultiAgent Systems}, pages 1305--1313, 2017.

\bibitem[Wilder et~al.(2018)Wilder, Onasch-Vera, Hudson, Luna, Wilson,
  Petering, Woo, Tambe, and Rice]{wilder2018field}
Bryan Wilder, Laura Onasch-Vera, Juliana Hudson, Jose Luna, Nicole Wilson,
  Robin Petering, Darlene Woo, Milind Tambe, and Eric Rice.
\newblock End-to-end influence maximization in the field.
\newblock In \emph{Proceedings of the 17th International Conference on
  Autonomous Agents and Multiagent Systems}, pages 1414--1422, 2018.

\bibitem[Wolsey(1982)]{wolsey1982analysis}
Laurence~A. Wolsey.
\newblock An analysis of the greedy algorithm for the submodular set covering
  problem.
\newblock \emph{Combinatorica}, 2\penalty0 (4):\penalty0 385--393, 1982.
\newblock \doi{10.1007/BF02579435}.

\bibitem[Zamani et~al.(2012)Zamani, Sanner, and Fang]{zamani2012symbolic}
Zahra Zamani, Scott Sanner, and Cheng Fang.
\newblock Symbolic dynamic programming for continuous state and action {MDP}s.
\newblock In \emph{Proceedings of the 26th AAAI Conference on Artificial
  Intelligence}, pages 1839--1845, 2012.

\bibitem[Zhang et~al.(2015)Zhang, Procaccia, and Vorobeychik]{zhang2015dynamic}
Haifeng Zhang, Ariel~D. Procaccia, and Yevgeniy Vorobeychik.
\newblock Dynamic influence maximization under increasing returns to scale.
\newblock In \emph{Proceedings of the 14th International Conference on
  Autonomous Agents and Multiagent Systems}, pages 949--957, 2015.

\end{thebibliography}
\clearpage
\appendix
\section*{Appendix}
\newtheorem{lemma}{Lemma}
This appendix provides complete proofs, boundary witnesses, algorithmic details, canonical configurations, and the full experimental sweep. The main paper is self-contained for the central model, polyhedral theorem, algorithm, and empirical claims.
\section{Complete Structural Proofs}
This appendix uses the timing and notation of the main paper. Fix a state--action
pair $(s,a)$ after simultaneous activation of accepted seeds, let
$X^0=S\cup A$, and abbreviate
\[
F_{s,a}(X)=X\cup\{i\in N\setminus X\mid\widetilde g_i(X;s,a)\geq0\}.
\]

\subsection{Closure structure and comparative statics}
\begin{lemma}[Synchronous least fixed point]
For a fixed $(s,a)$, suppose gains are strategically complementary. The iteration
$X^{r+1}=F_{s,a}(X^r)$ stabilizes at the least fixed point containing $X^0$, after
at most $|N\setminus X^0|$ nonempty rounds.
\end{lemma}
\begin{proof}
The operator is inflationary. Every nonterminal round adds an agent, giving the
round bound. Complementarity makes it isotone: for $X\subseteq Y$, an agent
enabled at $X$ is either already in $Y$ or remains enabled at $Y$. If $Y$ is any
fixed point containing $X^0$, induction gives $X^r\subseteq Y$ for every $r$;
hence the stabilized fixed point is least.
\end{proof}

\begin{lemma}[Fair asynchronous implementation]
Every fair one-agent-at-a-time activation schedule beginning at $X^0$ terminates
at the synchronous least fixed point $X^*$.
\end{lemma}
\begin{proof}
Every asynchronous iterate is contained in $X^*$: if its current set $Z$ is a
subset of $X^*$, complementarity implies that any agent enabled at $Z$ belongs to
$F_{s,a}(X^*)=X^*$. For the reverse inclusion, partition the synchronous process
into activation layers. Once earlier layers have entered the asynchronous set,
each member of the next layer remains enabled; fairness eventually examines it.
Induction over the finite layers gives equality.
\end{proof}

For the comparative-static clause, compare instances 1 and 2 with
$X_1^0\subseteq X_2^0$ and assume that whenever $X\subseteq Y$ and $i\notin Y$,
$\widetilde g_i^{1}(X)\leq\widetilde g_i^{2}(Y)$. If
$X_1^r\subseteq X_2^r$, this pointwise ordering implies
$X_1^{r+1}\subseteq X_2^{r+1}$; induction and limits order the closures. A larger
seed set or stronger retirement is a special case only if it satisfies this
cross-action ordering.

Finally, the action-consistent transfer
\[
d_i(s,a)=[-\widetilde g_i(S;s,a)]_+
\]
makes each offered seed weakly willing to enter under the actual announced action.
Ties favor migration, so accepted seeds form $X^0$. Later adopters receive no
transfer and enter only at nonnegative continuation-adjusted gain. Order
independence fixes the final and organic migrant sets. Activation layers are
defined by the synchronous protocol and can differ under asynchronous schedules.

For the heterogeneous interval-closure theorem, pointwise gain containment gives
$F^L(X)\subseteq F(X)\subseteq F^U(X)$ for every $X$. All iterations start at
the same $X^0$. If $X_L^r\subseteq X^r\subseteq X_U^r$, pointwise operator
ordering and isotonicity give
$F^L(X_L^r)\subseteq F(X^r)\subseteq F^U(X_U^r)$. Induction and finite
convergence prove $C^L\subseteq C\subseteq C^U$. Equality of endpoints uniquely determines
every intervening closure. Since $\widetilde g_i(S)\geq\ell_i(S)$, adding
$[-\ell_i(S)]_+$ makes every seed's worst-case net gain nonnegative. Setting
$\ell_i=\widehat g_i-\delta$ and $u_i=\widehat g_i+\delta$ gives the uniform-band
corollary.

For the closure-to-decision certificate, use backward induction. Terminal
envelopes equal the common terminal value. Suppose
$\underline W_{t+1}\leq W^m_{t+1}\leq\overline W_{t+1}$ for every admissible
model $m$. Its true closure for action $a$ lies in $\mathcal I(s,a)$, so monotonic
expectation and the minimum/maximum over that family imply
$\underline Q_t(s,a)\leq Q_t^m(s,a)\leq\overline Q_t(s,a)$. Maximizing over
actions preserves both inequalities for $W_t^m$. If one action's lower backup
dominates all rival upper backups, then for every $m$ and every rival $a$,
$Q_t^m(s,a^*)\geq\underline Q_t(s,a^*)\geq\overline Q_t(s,a)\geq Q_t^m(s,a)$,
which proves uniform optimality. Rectangularization is used only to make the
recursive envelope compositional; any correlated model contained in it inherits
the bound.

\subsection{Hardness and a simultaneous strict value of joint control}
Reduce weighted set cover with universe $U$, selectable sets $B_j$, and positive
weights $w_j$. Create a selector $a_j$ for each $B_j$ and an element agent $e_u$
for each $u$. Retirement is disabled. Selector $a_j$ has constant deficit $w_j$
and cannot migrate organically. Element $e_u$ has gain zero after at least one
migrated selector covering $u$, and otherwise has gain $-M$, where
$M=1+\sum_jw_j$. These gains are complementary. Let $\Phi$ count migrated
element agents and set $Q=|U|$.

Any set cover yields a feasible seed set of the same weight. Conversely, direct
seeding of an element costs $M$, whereas seeding every selector costs less than
$M$ and covers every element in a feasible set-cover instance. Thus no optimum
directly seeds an element. Its seeded selectors therefore form a set cover with
the same cost. The reduction is polynomial and proves NP-hardness.

For the separation, fix $k\geq2$ and agents $0,1,\ldots,k-1$, with agent 0 the
leader. There are retained, partial-retirement, and full-retirement levels with
retirement costs $0,1,2k$. The leader's pre-transfer gains at these levels are
$-2k,-1,0$. Every follower has gain zero if the leader is already migrated or
retirement is full, and gain $-2k$ otherwise. Gains are weakly increasing in the
migrant set. The target is all $k$ agents.

At partial retirement, seeding the leader costs one and triggers every follower,
so joint cost is at most $1+1=2$. A cost below two neither fully retires nor both
partially retires and activates the leader, so the joint optimum is two. With
retirement fixed at retained, full adoption requires the leader and therefore
its transfer $2k$; once seeded, followers migrate organically, so seed-only
optimum is exactly $2k$. With no seeds, neither retained nor partial retirement
activates the leader, whereas full retirement activates everyone at cost $2k$.
Thus retirement-only optimum is also exactly $2k$ in the same instance.

\subsection{Continuous-retirement breakpoint reduction}
Fix a seed set $A$ and write $C_x(A)$ for the least closure at retirement
intensity $x$. Because $q_i>0$, for $x\leq y$ and $X\subseteq Y$,
\[
h_i(X;A)+q_i x\leq h_i(Y;A)+q_i y.
\]
The comparative-static clause of the closure theorem therefore gives
$C_x(A)\subseteq C_y(A)$. Since $\Phi$ is monotone, the feasible intensities are
an upper set. The finite number of weak threshold inequalities and the convention
that equality activates an agent make this set closed, hence it is either empty or
$[x_A,\bar x]$.

The following event sweep finds $x_A$. Start with $x=0$ and compute $X=C_x(A)$.
If the target is not met, every waiting agent has negative gain at $(X,x)$. Raise
the intensity to
\[
x' = \min_{i\notin X}\left\{-h_i(X;A)/q_i\right\}.
\]
If $x'>\bar x$, the target is infeasible. Otherwise compute the full closure at
$x'$. At least one waiting agent enters, and complementarity may activate others
at the same event. Repeating adds an agent at every expansion, so there are at
most $|N\setminus(S\cup A)|$ expansions. No feasible intensity is skipped: for
every $y\in[x,x')$, all waiting agents remain strictly unprofitable at $X$, so
the closure stays $X$. The first event whose closure reaches the target is exactly
$x_A$. A direct implementation clips the first event to zero and ignores agents
already in the initial seed closure.

For fixed $A$, the robustly accepted seed bill is
\[
D_A(x)=\sum_{i\in A}[-h_i(S;A)-q_i x]_+ .
\]
It is continuous piecewise linear, with possible kinks only at
$-h_i(S;A)/q_i$. Adding the continuous piecewise-linear retirement cost $r(x)$
introduces only its declared kinks. On the feasible interval $[x_A,\bar x]$, the
total cost is therefore linear between consecutive points in the theorem's
candidate set. A linear function attains its minimum over each closed segment at
an endpoint (and if its slope is zero, both endpoints are minimizers). Taking the
least over all segments proves that a listed breakpoint contains a global optimum.
Enumerating $A$ then gives an exact continuous-retirement joint-cover solution;
the exponential dependence is confined to seed selection, not a retirement grid.

The affine form is not essential to finiteness. Suppose instead that, for every
fixed $(i,X,A)$, gain is a declared continuous, nondecreasing piecewise-affine
function of $x$, with finitely many segments, and remains complementary in $X$.
The sweep replaces $-h_i(X;A)/q_i$ by the first zero crossing above the current
intensity and adds intervening response kinks to its event queue. Cross-$x$
monotonicity still orders closures. At the inherited set, each seed deficit is
continuous piecewise affine, so adding its kinks to those of $r$ and $x_A$ again
gives a finite exact candidate set. Complexity then depends on the number of
declared segments as well as the number of agents.

\subsection{Polyhedral dynamic breakpoint recursion}
Write the continuous public state as $(z,b)$ and let a finite discrete action
$a$ choose $x\in[b,\bar x]$; the successor inherits $x$. For fixed $(t,z,a)$,
let $\mathcal P_{tza}$ be the finite complex obtained by cutting
\[
\mathcal D=\{(b,x):0\leq b\leq x\leq\bar x\}
\]
with all declared affine gain-zero, response, transfer, payoff, and transition
boundaries. In the induction step we additionally cut by every successor
platform-value breakpoint $x=\xi$ of $W_{t+1}(z',x)$. For gains generated by
participant continuation, we cut at successor participant-value breakpoints
before constructing gain-zero events. Thus on each cell $P$ the least closure is
fixed, transition weights are constant, and the complete backup has the form
\begin{equation}\label{eq:polyhedral-backup}
B_{tzaP}(b,x)=c_{tzaP}+\alpha_{tzaP}b+\gamma_{tzaP}x.
\end{equation}
This representation permits gains, seed deficits, payoffs, and primitive event
locations to depend directly on both $b$ and $x$.

\begin{theorem}[Polyhedral dynamic breakpoint recursion]
Under the finite-complex, complementarity, affine-cell, constant-transition,
piecewise-affine terminal-value, and all-boundary upper-semicontinuity conditions
stated in the main paper, $W_t(z,b)$ is piecewise affine. For fixed $b$, an exact
intensity is $b$, $\bar x$, or a vertical-fiber intersection with a declared
polyhedral boundary.
\end{theorem}
\begin{proof}
Proceed by backward induction. The claim holds at $T$ by the terminal condition.
Assume every $W_{t+1}(z',\cdot)$ has a finite affine-segment representation.
Its breakpoints induce finitely many lines $x=\xi$ in each predecessor complex;
after refining by them, the continuation expectation is affine on every cell,
which yields~\eqref{eq:polyhedral-backup}.

Fix a positive-area convex polygon $P$. Its projection on the $b$-axis is a
closed interval. Partition that interval at the $b$-coordinates of the vertices
of $P$. On each resulting interval, the vertical slice
$P\cap(\{b\}\times\mathbb R)$ is a closed interval
$[\ell_P(b),u_P(b)]$, and each endpoint is affine in $b$: it lies on one fixed
nonvertical polygon edge (a vertical edge contributes only a partition point).
Because~\eqref{eq:polyhedral-backup} is affine in $x$, its maximum on this slice
is attained at $\ell_P(b)$ or $u_P(b)$. Substitution gives two affine
value--intensity candidates on the cell projection.

Evaluate lower-dimensional faces separately because a boundary may have its own
assigned backup value. On a nonvertical edge, each vertical fiber meets the edge
at one point; both its intensity and affine backup are affine in $b$ along the
edge's projection. A vertical edge exists only at one $b$ and its affine backup
is maximized at one of its two vertices. A vertex contributes a single-point
candidate. Thus all face maxima are included without assuming that a neighboring
two-dimensional branch owns the boundary or has the same value there.

Collect these candidates over the finite cells and discrete actions. Their
tie-broken upper envelope changes only at segment endpoints, single-point
candidates, or pairwise affine crossings, so it is piecewise affine in $b$ on a
finite partition that also retains isolated boundary values. Shared event
boundaries are closed.
The attained branch on each boundary weakly dominates its one-sided limits by
upper semicontinuity; hence the envelope never substitutes an unattained
supremum for an action. Every fiber endpoint is either $x=b$, $x=\bar x$, or an
intersection with a declared boundary. This proves the candidate statement and
closes the induction. The construction is the polygon--fiber recursion implemented
by exact rational cell splitting and affine upper envelopes.
\end{proof}

\begin{corollary}[Separable inherited accounting]
Suppose current primitives depend on inherited $b$ only through feasibility and
an action-independent piecewise-affine term $\kappa_t(z,b)$. Then the earlier
one-dimensional breakpoint recursion is the special case in which
primitive event locations do not otherwise vary with $b$.
\end{corollary}
Indeed, subtracting $\kappa_t$ leaves an $x$-only event partition; embedding its
breakpoints as horizontal lines in $\mathcal D$ satisfies the theorem.

\paragraph{A nonseparable inherited-state event.}
On $\mathcal D$ with $\bar x=1$, split along
$e(b,x)=x-(1+b)/2=0$. Let the fixed-action backup be $x$ below the line and
$1+b-x$ above it. The two affine pieces agree on the boundary, so the backup is
upper semicontinuous. For every $b<1$, the unique optimum is
$x^*(b)=(1+b)/2$ with value $(1+b)/2$. The event has nonzero $b$ slope and is
neither a fixed $x$ breakpoint nor the inherited boundary $x=b$; it cannot be
represented by action-independent accounting plus an $x$-only primitive. It is
nevertheless solved exactly by the polyhedral theorem.

\paragraph{Failure boundaries.}
Upper-semicontinuity is necessary for attainment. On $[0,1]$, let a candidate
equal $x$ for $x<1/2$ and zero for $x\geq1/2$. Its supremum $1/2$ is approached
from the left but not attained, so testing the declared boundary and endpoints
cannot return an optimum. Nonpolyhedral dependence is a different boundary: an
otherwise valid stage term $b^2$ makes value non-piecewise-affine even when every
fixed-$b$ backup is affine in $x$. The theorem excludes both cases without
requiring global monotonicity of platform value or of gains in $b$.

\paragraph{A propagated continuation kink.}
Consider two dates, no seed choice, $x\in[b,1]$, and discount one. At the second
date let the payoff from choosing $y\in[x,1]$ be
$f(y)=1-|y-.6|$. Hence
\[
W_1(x)=\max_{y\in[x,1]}f(y)=
\begin{cases}1,&x\leq .6,\\1.6-x,&x>.6.
\end{cases}
\]
At the first date let immediate payoff be $.9x$. The exact backup is maximized at
the inherited continuation kink $x=.6$, with value $1.54$. An oracle that keeps
only the current endpoints compares values $1$ at $x=0$ and $1.5$ at $x=1$, and
chooses the wrong action. This example has no current cascade or transfer kink;
the missing candidate is created solely by the next-date value function.

\paragraph{Policy-consistent participant continuation.}
At terminal date set each participant value to its declared terminal utility.
Suppose the participant vector is known with $h-1$ decisions remaining. For each
current platform action and candidate interim migrant set, combine the finite
transition kernel with that vector to form join-versus-wait continuation gains.
These are counterfactual migrant sets after the current response: apply the
public-state kernel and next-date policy to each $Y$, without rerunning current
seed activation or closure. In particular, the wait branch for offered $i$
can omit $i$. The resulting gains determine the synchronous response under
the actual action. Evaluate every platform
backup, apply the fixed platform tie rule, and define each participant's $h$-date
value as current utility under the selected action plus expected $(h-1)$-date
value. Induction jointly constructs the feedback policy and all $\Delta V_i$.
The recursion makes the declared controlled-response model internally
policy-consistent.

\begin{proposition}[Joint affine propagation and boundary test]
\label{prop:primitive-continuous-complex}
Fix a finite horizon, finite agent and public-state sets, and a finite menu of
discrete platform actions and seed sets. Let inherited retirement be
$b\in[0,\bar x]$ and current retirement be $x\in[b,\bar x]$. For every date,
public state, discrete action, candidate interim migrant set, and counterfactual
post-response migrant set, assume the following primitives have a finite common
polygonal partition of $\{(b,x):0\leq b\leq x\leq\bar x\}$: participant flow
utilities, platform flow reward, and retirement cost are affine on each face;
public transition probabilities are constant on each face; and the successor's
inherited retirement is $x$. Assume terminal platform and participant values are
piecewise affine in $b$, with finitely many segments. For each fixed-action
backup, let $B_F$ be the affine formula assigned to a face $F$ of its refined
complex. At every vertex $v$ of $F$, require $B_F(v)\geq B_G(v)$ for each
higher-dimensional incident face $G$, extending both formulas to $v$.
If fixed-action gains are complementary in migrants, joint backward induction produces finite
piecewise-affine platform and participant values, an affine-on-segments selected
retirement policy, and the finite affine event complex required by
the main paper's polyhedral dynamic breakpoint theorem.
\end{proposition}
\begin{proof}
At date $T$ the asserted value representations are given. Suppose both platform
and participant values at date $t+1$ have finitely many affine segments for every
finite public state. Fix a current public state, discrete action, interim migrant
set $X$, and post-response migrant set $Y$. Split each primitive polygon at
$x=\xi$ for every breakpoint $\xi$ of every reachable successor value. On each
resulting face the expected participant continuation is a finite sum of
constant transition probabilities times affine functions of $x$, so it is
affine in $(b,x)$. This holds separately for $Y=X$ and $Y=X\cup\{i\}$.
The join-minus-wait difference $\Delta V_i$ is therefore affine on the face;
adding the affine current join-minus-wait utility makes each fixed-action gain
affine there.

There are finitely many discrete actions, migrant sets, and faces. Split all
faces by their gain-zero lines and by the zero lines of the seed deficits
$d_i=[-\widetilde g_i(S;s,a)]_+$. On each relative interior and each declared
boundary face, the signs of every gain and deficit are fixed; the weak-gain
acceptance convention assigns equality faces unambiguously. The synchronous
least closure and seed bill are consequently fixed and affine, respectively.
Platform flow reward and retirement cost are affine by assumption. Expected
platform continuation is affine after the successor-breakpoint splits, again
because its weights are constant. Thus every fixed-action backup has a finite
polygonal affine representation. Complementarity gives its least closure.
For incident faces $F\subset\overline G$, the difference $B_F-B_G$ is affine
on $F$. Nonnegativity at its vertices implies nonnegativity throughout $F$.
The finite comparisons therefore make each assigned boundary value at least
every incident one-sided limit. This is the upper-semicontinuity and attainment
condition in the main paper's polyhedral dynamic breakpoint theorem.

Apply that theorem to obtain a piecewise-affine platform value and a selected
feedback intensity $x^*(b)$ that is affine on each of finitely many segments.
Refine these segments at all intersections with primitive and successor-value
boundaries. The selected discrete action and realized closure are constant on
each resulting segment, while participant flow utility and expected participant
continuation, evaluated at $x^*(b)$, are affine in $b$. Their sum is the selected
participant value at date $t$, hence piecewise affine with finitely many
segments. This establishes the induction for both value vectors.
\end{proof}

\subsection{Conditional greedy guarantee}
\begin{theorem}[Conditional joint greedy guarantee]\label{thm:supp-greedy}
For every legacy level, suppose the closure statistic is nonnegative and
integer-valued, its baseline-adjusted value is monotone and submodular,
seed cost is nonnegative and modular and
independent of co-selected seeds; the target $Q$ is a positive integer; and
retirement cost is nonnegative. Enumerating
legacy levels and applying cost-aware greedy cover at each level returns a feasible
joint action costing at most $(1+\ln Q)$ times the joint optimum.
\end{theorem}
Fix $\lambda$ and write
$C_\lambda(A)=C(s,(\lambda,\theta,A))$,
$v_\lambda=\Phi(C_\lambda(\varnothing))$, and
$Q_\lambda=\max\{0,Q-v_\lambda\}$. If $Q_\lambda=0$, no seed is needed at this
level. Otherwise define
$f_\lambda(A)=\min\{Q_\lambda,\Phi(C_\lambda(A))-v_\lambda\}$.
The assumptions make $f_\lambda$ normalized, integer-valued, monotone, and
submodular. Seed cost is $\sum_{i\in A}c_i(\lambda)$, independent of co-selected
seeds. Let $B$ be the greedy set, residual
$q=Q_\lambda-f_\lambda(B)>0$, and $O$ a minimum-cost feasible seed set at
this level with cost $c^*$. Since $B\cup O$ is feasible, submodularity gives
\[
q\leq f_\lambda(B\cup O)-f_\lambda(B)
 \leq\sum_{i\in O\setminus B}
 [f_\lambda(B\cup\{i\})-f_\lambda(B)].
\]
Some seed in $O\setminus B$ therefore has marginal gain per cost at least
$q/c^*$. Greedy's ratio is no smaller. Charging its cost to newly covered integer
units charges a unit covered at residual $q$ at most $c^*/q$. Write
$\mathsf H_m=\sum_{j=1}^{m}1/j$ for the $m$th harmonic number. Greedy costs
at most $c^*\mathsf H_{Q_\lambda}\leq c^*(1+\ln Q_\lambda)
\leq c^*(1+\ln Q)$. Zero-cost positive-marginal seeds are absorbed
before ratios are formed.

Let the joint optimum at $\lambda^*$ have retirement and seed costs $r^*,c^*$.
The candidate produced at that enumerated level costs at most
$r^*+\alpha c^*\leq\alpha(r^*+c^*)$, where $\alpha=1+\ln Q$; selecting the least
cost candidate over levels preserves the bound. Without modular, seed-set-
independent costs, the displayed averaging argument does not apply to the
production heuristic's incremental action costs.

\subsection{Dynamic recursion, supporting error accounting, and aggregation}
Finiteness makes backward induction exact. At terminal date use $H$. Given
$W_{t+1}$, enumeration evaluates every feasible action, its least closure, and
its finite successor distribution, so the fixed-tie maximum is exactly the
Bellman value.

For a one-step comparison at a fixed retirement level, let $B$ be the
platform value of reaching the target before seed costs, $c^*$ the minimum
feasible seed cost, $c_g$ the greedy seed cost, and $V_N$ the best value of an
action that does not reach the target. The greedy guarantee gives
$c_g\leq\alpha c^*$, where $\alpha=1+\ln Q$. Write
$\delta_c=c_g-c^*$ and $\Delta_N=[V_N-(B-c^*)]_+$. The exact unrestricted backup is
$\max\{B-c^*,V_N\}$ and the greedy target action obtains $B-c_g$. Their gap is
\begin{align*}
\max\{\delta_c,V_N-(B-c_g)\}
 &=\delta_c+\max\{0,V_N-(B-c^*)\}\\
 &\leq(\alpha-1)c^*+\Delta_N.
\end{align*}
The $\Delta_N$ term accounts for an action that does not reach the target but
has greater value; it is zero when the target-reaching optimum dominates.
For a dynamic approximation, let $\widehat W_t$ be the computed value when
each date-$t$ backup may lose at most $\epsilon_t\geq0$ relative to its exact
maximizer. Define $L_t=\sup_s(W_t(s)-\widehat W_t(s))$. Comparing the approximate
backup with an exact maximizing action gives
$L_t\leq\epsilon_t+\beta L_{t+1}$ and $L_T=0$, hence
$L_0\leq\sum_{t=0}^{T-1}\beta^t\epsilon_t$.

\begin{theorem}[Exact aggregation]\label{thm:supp-aggregation}
Under within-type exchangeability of feasible actions, gains and closure, costs,
rewards, transitions, public information (or its orbit), and terminal value,
Bellman value is constant on permutation orbits and an optimal count action
exists. Migrant state therefore reduces losslessly to
$\prod_k(|N_k|+1)$ type-count states.
\end{theorem}
For aggregation, let $G$ be the product of permutation groups within declared
types. Exchangeability makes feasibility, gains, closure, costs, reward,
transition law, public information (or its orbit), and terminal value equivariant
under $G$. The terminal value is
constant on each orbit. If $W_{t+1}$ is orbit-invariant, then the Bellman
objective of $(s,a)$ equals that of $(\pi s,\pi a)$ for every $\pi\in G$.
Consequently $W_t$ is orbit-invariant and an optimal action orbit exists. Induction
proves the claim at every date. Migrant-set orbits are indexed by
$(|S\cap N_k|)_k$, giving $\prod_k(|N_k|+1)$ count states.

A deterministic canonical lift can choose, for example, the lowest-indexed
remaining labels. It realizes an optimal count action but is not invariant under
label permutations. If a symmetric labeled policy is desired, use the equivariant
optimal-action correspondence or randomize uniformly among within-type lifts.

\section{Examples for the Structural Conditions}
These small examples show how complementarity, submodularity, agent identity,
and boundary attainment enter the results.

\paragraph{Order dependence without complementarity.}
Let agents 0 and 1 start unmigrated.  Define $g_0(X)=1$ when $1\notin X$ and
$-1$ otherwise; define $g_1$ symmetrically.  From the empty set, a sequential
schedule examining 0 first adds 0 and then finds 1 unprofitable, ending at
$\{0\}$.  Reversing the order ends at $\{1\}$.  Each gain decreases after the
other agent migrates, exactly violating strategic complementarity.  Hence an
activation order affects the outcome in this instance.

\paragraph{Complementarity without submodularity.}
Agents 0 and 1 migrate only when seeded.  Organic agent 2 migrates if and only if
both 0 and 1 are present.  With $f(A)=|C(A)|$,
\[
f(\{0\})-f(\varnothing)=1,
\qquad
f(\{0,1\})-f(\{1\})=2.
\]
The larger marginal after adding seed 1 violates diminishing returns even though
agent 2's gain is monotone. A canonical complementary closure therefore does not,
by itself, justify greedy approximation.

\paragraph{Why identity can be essential.}
Take one high-value advertiser $h$ and one low-value advertiser $\ell$.  States
$\{h\}$ and $\{\ell\}$ have equal adoption count, but can have different first-price
bid distributions, platform revenue, remaining agents' deficits, and next learning
state.  Replacing $S$ by $|S|$ can therefore reverse the platform's action ranking.
Type-count aggregation avoids this failure only when every relabeling within a type
preserves all affected primitives.

\paragraph{Zero deficits and infeasibility.}
A ratio-based greedy implementation can divide by zero or overlook free organic
moves if it computes seed ratios before the no-seed closure.  The implemented oracle
first closes all weakly profitable agents.  If a positive residual remains and every
remaining candidate has zero capped marginal gain, it returns infeasible instead of
looping or selecting an arbitrary seed.  Unit tests cover both cases.

\paragraph{Inherited commitment need not be separable.}
On $0\leq b\leq x\leq1$, let the relevant event be
$x=(1+b)/2$ and let a fixed action's backup equal $x$ below the event and
$1+b-x$ above it. The branches agree at the event, whose unique maximizing
intensity is $(1+b)/2$. Because this boundary moves with $b$, no representation
as action-independent inherited accounting plus $x$-only events can recover the
policy. The polyhedral recursion retains it as an ordinary sloped cell boundary.

\paragraph{Why boundary attainment is required.}
Let a fixed-action backup on $[0,1]$ equal $x$ for $x<1/2$ and zero for
$x\geq1/2$. Its supremum is approached but never attained. Enumerating the
declared event and endpoints therefore cannot return an optimizer. The dynamic
theorem uses all-boundary upper semicontinuity to ensure that the selected
boundary value attains the adjacent supremum.

\section{Algorithms, Tie Rules, and Complexity}
Write $n=|N|$ for the number of agents and $\mathcal S$ for the finite
public-state set visited by a dynamic program.
\subsection{Least closure}
Initialize $X$ with inherited migrants and accepted seeds.  In each synchronous
round, evaluate every nonmigrant against the same snapshot and add all agents with
nonnegative continuation-adjusted gain.  Stop on an empty round.  Store each
nonempty added set as one activation layer.  There are at most $n-|S|$ successful
rounds and at most $O(n^2)$ gain evaluations when a gain query has unit cost.
The implementation also offers a sequential simulator for testing arbitrary fair
orders; it is not used to select a favorable cascade.

\subsection{Exact and greedy joint cover}
At each feasible legacy level, the exact oracle enumerates every subset of
remaining agents, constructs that complete proposed action, computes each offered
agent's deficit under that same action, and evaluates its least closure. It retains
the lowest-cost feasible candidate. Across levels, ties favor more retained
legacy capacity and then the lexicographically smallest seed tuple.  This takes
$|\Lambda|2^{n-|S|}$ closure calls.

The conditional-greedy oracle also enumerates legacy levels.  At each level it:
\begin{enumerate}
\item evaluates the no-seed closure, thereby absorbing every zero-deficit organic
      move before any ratio is formed;
\item evaluates each not-yet-closed candidate seed and its capped marginal target
      gain;
\item selects a positive-marginal seed with nonpositive incremental action cost
      first (largest cost reduction, then largest gain); otherwise maximizes
      marginal gain divided by the incremental cost of the resulting complete
      proposed action;
\item repeats until the target is reached, or returns explicit infeasibility if no
      remaining seed has positive marginal gain.
\end{enumerate}
It uses $O(|\Lambda|n^2)$ closure calls. Negative incremental costs can arise only
in the general action-dependent case and are treated as dominating improvements.
The logarithmic ratio additionally
requires modular, seed-set-independent costs, in which case incremental action
cost equals the selected seed's fixed cost. With composition-dependent costs or
non-submodular value, the output remains a reproducible feasible heuristic but
carries no ratio.

\subsection{Continuous-retirement event sweep}
For fixed $A$, first close at $x=0$. If the target is unmet, compute each waiting
agent's next event $-h_i(X;A)/q_i$, advance to the smallest event, and recompute
the full closure. Stop at the first target-reaching event or at $\bar x$. Each
event adds an agent, so at most $n-|S\cup A|$ closures and $O(n^2)$ gain queries
are needed. Evaluate joint cost only at the first feasible event, the endpoint,
the seed zero-deficit events, and the retirement-cost kinks. This removes
retirement-grid error for each seed set; exact optimization over unrestricted
seed sets still enumerates $2^{n-|S|}$ choices.
The implemented affine routine returns the first feasible event, the exact minimizing candidate,
induced closure, paid-seed cost, candidate intensities, and number of cascade
expansions; the random continuous benchmark calls this same routine.
For monotone piecewise-affine gains, the same sweep queues declared response kinks
and uses the next zero crossing on the current segment; its bound additionally
scales with the number of listed segments.

\subsection{Exact polyhedral Bellman recursion}
\noindent\textsc{POLYHEDRAL-BELLMAN}$(T)$ maintains an exact affine envelope for
each finite public state and remaining horizon.
\begin{enumerate}
\item Store the terminal platform-value envelope in inherited commitment $b$.
For policy-consistent gains, also store each participant's terminal value.
\item For $h=1,\ldots,T$, each public state $z$, and each discrete action $a$,
start from the feasible triangle $0\leq b\leq x\leq\bar x$. Split it by every
declared gain-zero, response, seed-deficit, payoff, and transition line and by
$x=\xi$ for every breakpoint $\xi$ of each reachable $(h-1)$-date platform
envelope. For policy-consistent gains, first propagate all reachable participant
value breakpoints and form the gain-zero lines on those pieces.
\item On a cell interior, compute the least closure; verify every closure-event
sign is constant on the cell. Combine stage value, transfer bill, constant
transition weights, and the selected successor segments into one affine backup.
Reject gaps, positive-area overlaps, inconsistent attained boundary values, or a
boundary value below an adjacent one-sided limit.
\item For every nonvertical polygon edge, express its vertical-fiber endpoint as
$x=p+qb$ and substitute it into the affine backup. Construct the exact
tie-broken upper envelope of all resulting value--intensity segments, coalescing
adjacent identical policies. Store action and event provenance with each segment.
For policy-consistent gains, evaluate participant flow and continuation along
the selected policy to obtain their $h$-date piecewise-affine values.
\end{enumerate}
All topology and crossings use rational arithmetic; floating point is used only
when serializing reported values. If $C_{hza}$ is the number of refined cells,
$E_{hza}$ their total nonvertical edges, and $L_{hz}$ the output-envelope size,
the structural work is
$O(\sum_{h,z,a}(C_{hza}+E_{hza})+\text{envelope-work}(E_{hza}))$ plus closure
queries. The implementation builds each one-dimensional envelope by endpoint
sweep and slope-sorted affine hull. This is polynomial in the explicit complex,
not in its primitive description; cell count, seed menus, and labeled public
states may be exponential.

\subsection{Interval closure and Bellman envelopes}
The interval oracle runs the synchronous closure twice, once using lower gain
endpoints and once using upper endpoints, while validating finite ordered bounds
at every query. It prices a proposed seed from its lower endpoint. Given
$b=|C^U\setminus C^L|$ ambiguous agents, the exact finite envelope enumerates at
most $2^b$ intermediate closures for that action, evaluates reward and successor
bounds, and stores its minimum/maximum backup. Backward induction maximizes lower
and upper action backups separately. The reported dominance margin is
$\underline Q(a^*)-\max_{a\ne a^*}\overline Q(a)$; a nonnegative margin is the
action certificate. This exponential dependence is on unresolved ambiguity, not
the entire population, but no general small-$b$ claim is made.

\subsection{Set-state and count-state dynamic programs}
The set-state recursion visits dates in reverse order.  For every reachable tuple
$(t,S,\bar\lambda,\mu)$ it stores platform value, selected action, induced closure,
participant continuation vector, successor distribution, and the number of tied
maximizers.  The fixed tie rule makes repeated runs identical.

Before count aggregation, the implementation checks that switching costs and
supplied reward/transition signatures agree within each proposed type. Gain, action,
public-state, and terminal equivariance remain explicit model obligations. The test
suite audits them by relabeling the benchmark families. Only then is a model
quotiented by type counts; a failed implemented check raises an error.
The count solver works directly on count actions. Its deterministic canonical lift
is an implementation device, not a label-invariant policy; uniform randomization
over within-type lifts supplies a symmetric labeled realization when required.

\begin{table}[t]
\centering
\small
\caption{Worst-case structural complexity, counting oracle evaluations.}
\begin{tabular}{@{}p{.38\linewidth}p{.56\linewidth}@{}}
\toprule
Routine & Bound \\
\midrule
Least closure & $O(n^2)$ gain queries \\
Exact joint cover & $|\Lambda|2^{n-|S|}$ closures \\
Continuous retirement, fixed $A$ & $O(n^2)$ gain queries \\
Conditional greedy & $O(|\Lambda|n^2)$ closures \\
Set-state dynamic program & $O(T|\mathcal S|\max_s|\mathcal A(s)|)$ backups \\
Count migrant states & $\prod_k(|N_k|+1)$ \\
Interval action envelope & $O(2^{|C^U\setminus C^L|})$ outcomes \\
Polyhedral Bellman & finite cell edges and affine-envelope candidates \\
\bottomrule
\end{tabular}
\end{table}

\section{Extended Experimental Protocol and Results}
\subsection{Canonical configurations}
Exact and scaling experiments use four run-level seeds: 11, 29, 47, and 83. Exact
control has horizon three, $\beta=.95$, and population sizes 8, 10, 12, and 14.
Its regimes are coupled, substitutable, and weak cascade. Scaling has horizon two
and sizes 8, 100, 200, 300, and 500. The baseline advertising configuration
uses 16 run-level seeds, eight head and 32 tail advertisers, 80 rounds, and
horizon two. Policies are dynamic
joint, myopic joint, seed only, retirement only, and type blind. The ten settings
cover the baseline; removal of composition, legacy, retirement, or targeting;
weaker and stronger cascades; threshold complementarity; reversed values; and
altered adaptation.

The heterogeneous-network study uses 16 graph seeds, ten agents, a horizon of four,
and four estimation sample sizes. Its five policies are dynamic joint, myopic
joint, greedy receding, seed only, and retirement only.
The continuous-retirement benchmark uses a separate set of 16 fixed seeds with
the same ten-agent topology generator. Agent-specific public-response slopes are uniformly distributed on
$[1.45,1.95]$. Intensity lies in $[0,1]$; retirement cost has slopes 2.2 and 3.5
around kink .55. The target is 80\% adoption, all seed subsets are enumerated,
and exact events are compared with grids of width .5, .25, and .1.

Per-instance policy outcomes are retained before aggregation: the appendix
reports the configurations and complete comparison tables, and the accompanying
code package contains the 64 interval-certificate rows, 1,600 advertising
controller-period records, and an 80-impression baseline trace.

\subsection{Inherited-state polyhedral benchmark}
The dynamic continuous-control benchmark uses 16 fixed seeds, six agents, three
dates, $x\in[b,1]$, and all 64 seed subsets at every decision.  Every coefficient
is rational, so polygon splits, affine crossings, and Bellman envelopes are exact.
The seeds are 101, 113, 127, 139, 151, 163, 179, 191, 211, 223, 239, 251,
263, 277, 293, and 307. Python's \texttt{random.Random} is initialized with
$104729s+37$ for seed $s$. Every threshold choice and jitter below is uniform
over its listed four values.
Write $z$ for the public phase and $\tau_{zi}$ for agent $i$'s activation
threshold in that phase. For random seed $s$, the final-date threshold of agent 0 is drawn from
$\{.27,.29,.31,.33\}$ and those of agents $i=1,\ldots,5$ equal
$(11+2i)/20$ plus a jitter in $\{0,.01,.02,.03\}$. Earlier phases add $.2$ per
remaining phase. Given current migrants $X$, seed set $A$, inherited retirement
$b$, and chosen retirement $x$, an unseeded agent's gain is
\[
  g_i(X;b,x,A)=x-\tau_{zi}-.2b+.05|X|.
\]
Thus gains are complementary in $X$, while the gain-zero lines have nonzero slope
in inherited commitment. A seeded agent is paid its nonnegative deficit at
$X=\varnothing$, before other offered agents enter, plus a $.01$ seed fee. The stage retirement charge is
$r_z(x-b)$ with $r_z\in\{.1,.3,1.5\}$; final-stage inherited commitment also
enters payoff as $-.4b$. Agent 0 contributes terminal-phase benefit 2 upon
migration. Public phase advances deterministically, and the chosen $x$ becomes
the successor's inherited $b$.
At each date the closure starts from that date's offers; the carried public
state is phase and retirement commitment.
For phases $z=0,1,2$, the rates are respectively $(.1,.3,1.5)$, the
discount factor is one, and terminal value after phase 2 is zero. With
$C_z(A;b,x)$ the synchronous closure from $A$, the complete stage payoff is
\begin{align*}
J_z(A;b,x)={}&2\mathbf 1\{z=2,\,0\in C_z(A;b,x)\}
 -.4b\mathbf 1\{z=2\}\\
&-r_z(x-b)-.01|A|\\
&-\sum_{i\in A}[\tau_{zi}+.2b-x]_+.
\end{align*}
There are no other flow or terminal terms. The public phase increments
deterministically, with $x$ inherited as next date's $b$.
Here $x$ captures current relief from the remaining legacy option, whereas the
negative $b$ coefficients encode switching strain and foregone legacy service
from earlier commitment. Together they make earlier retirement affect both
later migration and reward, creating sloped event lines in the $(b,x)$ plane.

The exact solver partitions the feasible triangle by gain-zero and transfer-zero
lines, then refines predecessor cells by every successor-envelope breakpoint.
On each cell it computes closure and one affine Bellman backup; the polygon--fiber
envelope selects the exact intensity. Grid comparators solve the same three-date
problem on meshes $.25$, $.10$, and $.05$. The no-propagated-events comparator uses
all current cascade, transfer, and payoff events but suppresses propagated
continuation events at the initial decision. The direct-$b$ ablation removes the
$-.2b$ gain coefficient and the inherited payoff coefficient, solves that altered
model, and evaluates its selected initial action in the original model. This last
comparison measures policy loss, not the difference between two model values.

\begin{table}[t]
\centering\small
\caption{Inherited-state polyhedral control on 16 paired rational instances.
Regret is exact value minus comparator value; intervals are paired Student-$t$
95\% confidence intervals (CIs). Work counts exact candidates or grid action
evaluations.}
\label{tab:supp-polyhedral-dynamic}
\resizebox{\linewidth}{!}{\begin{tabular}{lrrrr}
\toprule
Policy & Regret & Future event & Changed & Work \\
\midrule
Exact polyhedral & 0.000$\pm$0.000 & 100\% & 0\% & 3158 \\
Grid $0.25$ & 0.045$\pm$0.002 & 0\% & 100\% & 2240 \\
Grid $0.10$ & 0.014$\pm$0.003 & 0\% & 100\% & 9152 \\
Grid $0.05$ & 0.011$\pm$0.002 & 0\% & 100\% & 30912 \\
No propagated events & 0.078$\pm$0.003 & 0\% & 100\% & 238 \\
No direct $b$ effect & 0.016$\pm$0.001 & 0\% & 100\% & 3076 \\
\bottomrule
\end{tabular}
}
\end{table}

\begin{table*}[t]
\centering
\caption{Per-instance initial decisions in the inherited-state experiment.
$x^*$ and $W^*$ are the exact initial intensity and value; $\Delta_{.05}$ and
$\Delta_{\rm blind}$ are regrets of the finest grid and the current-event-only
candidate set. $x_{\rm abl}$ is the initial intensity selected after removing
direct inherited-state effects. The exact initial seed set is empty in each row;
``cont.'' records that its selected intensity is a propagated continuation
boundary.}
\label{tab:polyhedral-per-instance}
\begin{tabular}{rrrrrrr}
\toprule
Seed & $x^*$ & $W^*$ & Exact event & $\Delta_{.05}$ & $\Delta_{\mathrm{blind}}$ & $x_{\mathrm{abl}}$ \\
\midrule
101 & 0.3625 & 1.8188 & cont. & 0.0138 & 0.0725 & 0.2900 \\
113 & 0.3875 & 1.8062 & cont. & 0.0063 & 0.0775 & 0.3100 \\
127 & 0.3875 & 1.8062 & cont. & 0.0063 & 0.0775 & 0.3100 \\
139 & 0.3875 & 1.8062 & cont. & 0.0063 & 0.0775 & 0.3100 \\
151 & 0.3375 & 1.8313 & cont. & 0.0063 & 0.0675 & 0.2700 \\
163 & 0.3625 & 1.8188 & cont. & 0.0138 & 0.0725 & 0.2900 \\
179 & 0.4125 & 1.7937 & cont. & 0.0138 & 0.0825 & 0.3300 \\
191 & 0.4125 & 1.7937 & cont. & 0.0138 & 0.0825 & 0.3300 \\
211 & 0.3625 & 1.8188 & cont. & 0.0138 & 0.0725 & 0.2900 \\
223 & 0.4125 & 1.7937 & cont. & 0.0138 & 0.0825 & 0.3300 \\
239 & 0.3625 & 1.8188 & cont. & 0.0138 & 0.0725 & 0.2900 \\
251 & 0.4125 & 1.7937 & cont. & 0.0138 & 0.0825 & 0.3300 \\
263 & 0.4125 & 1.7937 & cont. & 0.0138 & 0.0825 & 0.3300 \\
277 & 0.4125 & 1.7937 & cont. & 0.0138 & 0.0825 & 0.3300 \\
293 & 0.4125 & 1.7937 & cont. & 0.0138 & 0.0825 & 0.3300 \\
307 & 0.3875 & 1.8062 & cont. & 0.0063 & 0.0775 & 0.3100 \\
\bottomrule
\end{tabular}

\end{table*}

The exact policy selects a propagated continuation boundary in all 16 instances.
All three grids change the initial action and have positive regret in every
instance; mean regret remains $.0114\pm.0019$ at width $.05$, despite 30,912 mean
grid action evaluations versus 3,158 exact candidates. Omitting continuation
events produces the largest loss, $.0778\pm.0027$, and only 238 current-event
evaluations. Removing direct inherited-state effects changes every initial action
and loses $.0156\pm.0005$ under original-model evaluation. These comparisons
separately test backward event propagation and nonseparable inherited-state
dependence. The work counts compare candidate evaluations and grid actions;
the exact algorithm's complexity also depends on the size of its event complex.

\subsection{Persistent-migration continuous check}
This two-agent, two-date instance tests the joint model on the same path. The
public state is $(S,b)$, initially $(\varnothing,0)$; $S$ persists, and the
platform chooses an offer set $A\subseteq\{0,1\}\setminus S$ and retirement
$x\in[b,1]$. Discount is one. With $X$ the interim migrant set, gains are
\begin{align*}
g_0(X;x,t)&=x-3/5,\\
g_1(X;x,t)&=x-\tau_t+\tfrac{7}{10}\mathbf 1\{0\in X\},
\end{align*}
where $\tau_0=2$ and $\tau_1=23/20$. Each offered agent receives the
pre-activation deficit $[-g_i(S;x,t)]_+$; synchronous closure then adds every
nonnegative-gain nonmigrant. Write $C(S,A;x,t)$ for the resulting migrant set.
Stage payoff is
\begin{align*}
J_t(S,A,b,x)={}&\tfrac1{10}|C(S,A;x,t)|\mathbf 1\{t=0\}\\
&-r_t(x-b)-\sum_{i\in A}[-g_i(S;x,t)]_+,
\end{align*}
where $(r_0,r_1)=(17/10,3)$. Terminal value is 5 if both agents have
migrated and zero otherwise. There are no other rewards or transitions.

Exact rational backward induction over the four migrant sets and their feasible
offer subsets yields $W_0(\varnothing,0)=837/200$. It offers agent 0 and sets
$x_0=9/20$, paying $3/20$. Closure leaves $S_1=\{0\}$. At date 1 the
controller keeps $x_1=9/20$ and offers nobody; agent 1 then has gain zero and
enters organically. The path payoff is
$5+1/10-(17/10)(9/20)-3/20=837/200$.
The $9/20$ threshold is a date-1 follower event: at date 0 the same follower
still has negative gain even after agent 0 enters. Thus the initial choice
uses a propagated future boundary. With $A=\varnothing$ throughout, the
optimum chooses $x_0=3/5$: agent 0 enters at date 0, agent 1 follows at date
1, and the value is $5+1/10-(17/10)(3/5)=102/25$. With $x=b=0$
throughout, the optimum offers agent 0 at date 0 and agent 1 at date 1,
paying $3/5$ and $9/20$; its value is $5+1/10-3/5-9/20=81/20$. The
accompanying rational script enumerates every feasible offer subset and event
cell and checks these values and the full successor path.

The advantage is stable across a small exact parameter family. Let
$d=\tau_1-7/10$ be agent 1's date-1 activation threshold after agent 0
enters, and write $r$ for the first-date retirement cost rate. We enumerate
$r\in\{13/10,3/2,17/10,19/10\}$ and
$d\in\{7/20,2/5,9/20,1/2\}$, keeping all other primitives fixed.
The optimal first action throughout this family follows from four cases.
If $A_0=\{0\}$ and $x_0<d$, agent 1 still has deficit $d-x_0$ at
date 1. Paying that deficit costs less than increasing retirement by
$d-x_0$, which costs $3(d-x_0)$. The resulting payoff is
$9/2-d+(2-r)x_0$, increasing in $x_0$ since $r<2$.
If $A_0=\{0\}$ and $d\leq x_0<3/5$, agent 1 follows at date 1 without
another action, giving $9/2+(1-r)x_0$, decreasing since $r>1$.
For $x_0\geq3/5$, agent 0 enters without payment and the best value is at
most $51/10-(3/5)r$. Thus the best first offer of agent 0 uses $x_0=d$.
With $A_0=\varnothing$, the best route to both migrants either reaches
$x_0=3/5$ immediately or waits to offer agent 0 at date 1; the latter loses
the first-date reward $1/10$ relative to offering agent 0 at $x_0=d$.
For $x_0<d$, the cheapest date-1 completion sets $x_1=d$ and pays agent 0;
for $d\leq x_0<3/5$, it keeps $x_1=x_0$ and pays agent 0.
These branches peak at $x_0=d$, so the no-offer value is at most
$\max\{51/10-(3/5)r,\;22/5+(1-r)d\}$.
Finally, any $A_0$ containing agent 1 costs at least $2-x_0$ for that offer.
If $x_0\leq3/5$, stage reward is at most $1/5$ and total value is at most
$19/5$; if $x_0>3/5$, retirement costs at least $(3/5)r$, giving an even
smaller bound. The proposed joint value is at least $81/20>19/5$.
Consequently all 16 cases choose $A_0=\{0\}$ and $x_0=d$, followed by no
offer and no further retirement. Their three optimal values are
\begin{align*}
W^{\rm joint}&=\tfrac92+(1-r)d,\\
W^{\rm retire}&=\tfrac{51}{10}-\tfrac35r,\\
W^{\rm offers}&=\tfrac92-d.
\end{align*}
The retirement-only policy uses $x_0=3/5$; the offers-only policy pays
agent 0 at date 0 and agent 1 at date 1, both at $x=0$.
Consequently the two strict advantages are
$(3/5-d)(r-1)$ and $d(2-r)$. Their minima over the grid are $3/100$ and
$7/200$, respectively. The artifact records all 16 exact values and checks
both formulas against exhaustive event enumeration.

\subsection{Three-agent persistent cascade and event checks}
The next instance adds a follower to the two-agent model while retaining its
retirement costs, first-date flow reward $|C|/10$, terminal reward 5 for full
migration, and state $(S,b)$. Agent 0 and agent 1 have the gains above. For
agent 2, set
\begin{align*}
g_2(X;x,t)&=x-\sigma_t+\tfrac35\mathbf1\{1\in X\},\\
(\sigma_0,\sigma_1)&=(5/2,1).
\end{align*}
Agent 2 does not affect the other agents. Offered agents receive
$[-g_i(S;x,t)]_+$ before activation, and each date uses synchronous closure.
At $(S,b)=(\varnothing,0)$ the exact policy offers agent 0 and chooses
$x_0=9/20$. It pays $3/20$ and reaches $S_1=\{0\}$. At date 1 it keeps
$x_1=9/20$ and offers nobody: agent 1 has gain zero, enters first, and
raises agent 2's gain from $-11/20$ to $1/20$. Both enter organically.
The resulting value is $837/200$. With offers forbidden, the optimum uses
$x_0=3/5$ and has value $102/25$. With retirement fixed at zero, the
optimum pays agent 0 at date 0 and agents 1 and 2 at date 1. Their
pre-activation deficits are $3/5$, $9/20$, and $1$, respectively, giving
$5+1/10-3/5-9/20-1=61/20$.

The threshold is optimal throughout its neighboring continuous branch. Fix
$A_0=\{0\}$ and $2/5\leq x_0\leq3/5$. Keeping $x_1=x_0$ is cheapest:
below $9/20$, paying agent 1's deficit $9/20-x_0$ costs less than retiring
by the same amount at date-1 rate 3; agent 2 then enters freely because
$x_0\geq2/5$. Above $9/20$ both followers enter without an offer. The branch
value is
\[
\begin{aligned}
W_{0,\{0\}}(x_0)
&=\tfrac92-\tfrac7{10}x_0-(\tfrac9{20}-x_0)_+\\
&=\begin{cases}
\tfrac{81}{20}+\tfrac3{10}x_0,&x_0\leq\tfrac9{20},\\
\tfrac92-\tfrac7{10}x_0,&x_0\geq\tfrac9{20}.
\end{cases}
\end{aligned}
\]
Its slopes put the maximum at the future follower threshold $9/20$.

The following table checks all eight first-date offer sets. For each set,
retirement and every second-date offer are optimized. Thus $837/200$ is
the global initial-action value:
\[
\begin{array}{c|cc@{\qquad}c|cc}
A_0&x_0^*&W_0&A_0&x_0^*&W_0\\\hline
\varnothing&.45&4.085&\{0\}&.45&4.185\\
\{1\}&.60&2.780&\{2\}&.60&2.280\\
\{0,1\}&.60&2.780&\{0,2\}&.60&2.280\\
\{1,2\}&1&1.100&\{0,1,2\}&1&1.100
\end{array}
\]

This model also provides a direct check of the dynamic theorem's inputs.
Its finite public component has eight migrant sets. On the feasible triangle
$0\leq b\leq x\leq1$, the only interior primitive gain-zero and
transfer-zero intensities are $x=2/5$, $9/20$, and $3/5$; the remaining
gain-zero values are at or beyond $x=1$. Each fixed seed set and each
closure region therefore has an affine stage payoff in $(b,x)$, while the
successor migrant set is constant inside the region. Since $x$ becomes the
next inherited $b$, refining by the successor envelope's breakpoints
completes the finite event complex. A larger migrant set weakly raises every
remaining gain. Any offer policy for a smaller set can be used from a larger
set after dropping offers to agents already present; this weakly lowers its
seed bill and weakly raises closure. Flow and terminal rewards are monotone
in that closure, while retirement cost is unchanged. Backward induction
therefore makes continuation value monotone in the migrant set. At a gain-zero
event, the weak-gain tie adds migrants, and seed deficits and retirement cost
are continuous. The assigned boundary backup consequently dominates adjacent
one-sided limits, satisfying the finite face comparison in
Proposition~\ref{prop:primitive-continuous-complex}. The accompanying rational solver
enumerates all eight migrant sets and feasible offer subsets, constructs
these cells, and checks the path and both single-lever optima.

\subsection{Persistent-identity continuous benchmark}
This benchmark keeps the migrant set between dates while the controller chooses
a real retirement intensity $x\in[b,1]$ and named offers. We generate 16
rational instances each at $n=6$ and $n=8$, with three decision dates. Each
network has a leader, a first branch, and a bridge to a second branch; positive
directed edges make an entered agent raise its successors' join gains. Let
$\tau_{it}$ be agent $i$'s threshold at date $t$, and let $w_{ji}\geq0$ be the
weight of the directed edge from $j$ to $i$. For interim migrant set $X$,
the gain before transfer is
$g_i(X;x,t)=x-\tau_{it}+\sum_{j\in X}w_{ji}$.
The source script records the threshold and edge generator. Nonleaders have
high first-date thresholds; their thresholds fall in the next two dates.
The public state is $(t,S,b)$. Write $C(S,x,A)$ for the resulting least
closure; the successor keeps the exact set $S'=C(S,x,A)$
and commitment $b'=x$. Each date gives $.09$ per migrant. Terminal value is
the sum of heterogeneous agent values plus a $1.8$ full-adoption bonus.
Retirement increments cost $r_t(x-b)$ with $r_t=(1.7,3.0,3.8)$; every offered
agent is paid its deficit under the selected $x$ and pre-activation set $S$.
At six agents we enumerate all offer subsets; at eight agents we enumerate all
subsets of size at most two. The single-lever and fixed-grid comparators use
the same menu and objective.

\paragraph{Exactness of the event sweep.}
Let $E$ contain $0,1$ and every value in $[0,1]$ of
$\tau_{it}-\sum_{j\in Y}w_{ji}$, for each agent $i$, date $t$, and subset $Y$
of $i$'s incoming neighbors. These are all possible gain-zero and seed-deficit
events. We show by backward induction that, for every migrant set $S$,
$W_t(S,b)$ is convex on each open interval $I$ between consecutive points of
$E$, is monotone in $S$, and takes at each event a value at least its left
limit. All three statements hold for the terminal reward.

Suppose they hold at date $t+1$. For a fixed offer set $A$ and $x\in I$,
the least closure is constant, the seed bill is affine in $x$, and the
retirement bill is $r_t(x-b)$. The fixed-action backup is therefore affine in
$(b,x)$ plus $W_{t+1}(C,x)$, which is convex in $x$ on $I$. Its maximum on the
part of $I$ above $b$ occurs at $x=b$ if $b\in I$, or at an endpoint of $I$.
The event value dominates the left limit at the upper endpoint: the closure
can only grow there, the seed bill is continuous, and continuation value is
monotone in migrants and attains at least its left limit. Applying this argument
successively to the intervals above $b$ leaves only $x=b$ and event points
$x\in E$ as candidates.

For $b\in I$, an event candidate has value $r_t b+c$ for a constant $c$;
its feasibility is fixed throughout $I$. The $x=b$ candidate is affine in
$b$ plus $W_{t+1}(C,b)$ and is convex on $I$. Taking the maximum over the
finite offer menu preserves convexity. Monotonicity in $S$ follows because the
menu is downward closed: from a larger migrant set, drop offers to agents
already present, pay no more, and reach at least the former closure. At an
event, weak-gain activation adds migrants and the seed bill is continuous,
giving the asserted boundary value for $x=b$; any later event candidate stays
feasible as $b$ reaches the event and has an affine limit. This completes the
induction. Since the
initial commitment $b=0$ belongs to $E$, every selected retirement intensity
has an optimum in $E$. The event enumeration is therefore exact for this
benchmark's continuous action interval.

\begin{table*}[t]
\centering\small
\caption{Persistent-identity continuous benchmark. Each row has 16 three-date instances. Entries are means $\pm$ 95\% Student-$t$ intervals; policy gaps are paired by instance. Organic is the mean fraction of final migrants who entered without payment.}
\label{tab:persistent-scale}
\begin{tabular}{ccrrrrrr}
\toprule
Agents & Offer menu & Joint value & Gap: retire & Gap: offers & Grid $.10$ regret & Grid $.05$ regret & Organic \\
\midrule
6 & 64 & $5.887\pm0.076$ & $0.038\pm0.018$ & $2.383\pm0.029$ & $0.042\pm0.016$ & $0.021\pm0.010$ & $89.6\%$ \\
8 & 37 & $7.577\pm0.079$ & $0.063\pm0.023$ & $5.912\pm0.051$ & $0.032\pm0.014$ & $0.019\pm0.010$ & $88.3\%$ \\
\bottomrule
\end{tabular}
\end{table*}

The joint-retirement gap is strictly positive in 10 of 16 six-agent instances
and 15 of 16 eight-agent instances. The first selected intensity is absent
from that instance's first-date primitive event set in all 32 runs; it is
created by a later migration threshold. Every run reaches full final adoption.
The raw file records each instance's first action, final migrant count,
organic entrants, event count, explored states, and runtime. All paired
comparisons use the same generated network and the same tie rule.

\subsection{Persistent migration with inherited gain events}
This check combines the two structural features tested separately above.
It uses the same three-date, two-branch threshold networks and seeds
$0,\ldots,15$ as the persistent-identity benchmark, at four and six agents.
Every migrant set persists. At each date the platform chooses continuous
$x\in[b,1]$ and at most two named offers; the menu includes every eligible
subset of size zero, one, or two. The retirement rates, $.09$ per-migrant
flow reward, heterogeneous positive terminal values, and $1.8$ full-adoption bonus
are those of the preceding benchmark. The added response primitive is
the inherited switching strain:
\[
g_i(X;b,x,t)=x-\tau_{it}-\tfrac15b+\sum_{j\in X}w_{ji}.
\]
An offer to $i$ pays
$[\tau_{it}+\tfrac15b-x-\sum_{j\in S}w_{ji}]_+$ before activation.
Write $C(S,b,x,A)$ for the least closure under those inputs. Thus the public
state is $(t,S,b)$, its successor is $(t+1,C(S,b,x,A),x)$,
and both activation and transfer-zero lines have slope $1/5$ in the
$(b,x)$ diagram. This is the same leader-and-bridge migration structure
used above, with a prior-retirement effect on later incentives.
The leader and a weak bridge connect two migration branches, so a named
offer can start adoption in one branch before the other becomes viable.
Positive network effects and switching costs are central factors in
incumbent-platform migration~\cite{biglaiser2022migrating,siciliani2019switching}.

\paragraph{Matched generator.}
All thresholds and edge weights below are integers divided by 100;
$U(B)$ denotes a uniform draw from a finite integer set $B$. For $n$ agents,
put $m=\lfloor n/2\rfloor$. Each direct edge $i-1\to i$ has base weight 70 for
$i=1$, 12 for $i=m$, and 48 otherwise, plus a uniform integer in
$\{-4,\ldots,4\}$. For $i\geq3$ and $i\ne m$, a skip edge $i-2\to i$
has weight $9+U(\{0,\ldots,4\})$. The date-1 thresholds are
$60+U(\{-3,\ldots,3\})$ for agent 0,
$113+U(\{-4,\ldots,4\})$ for agent 1,
$64+U(\{-8,\ldots,8\})$ at the bridge, and otherwise
$92+3(i-2)+U(\{-5,\ldots,5\})$ before the bridge or
$92+3(i-m-1)+U(\{-5,\ldots,5\})$ after it. Date 0 adds 65 to every
nonleader threshold; date 2 subtracts 8 from every date-1 threshold.
Terminal agent values are $65+U(\{-8,\ldots,8\})$, again divided by 100.
For run seed $s$, Python's \texttt{random.Random} starts at
$92821+7919s+101n$; the artifact fixes the draw order.

\paragraph{Exact event construction.}
For fixed $(t,S,A)$ put $u=x-b/5$. Positive edge weights make the least
closure monotone in $u$. Starting from $X=S\cup A$, the next activation level
is
\[
e(X)=\min_{i\notin X}
\left(\tau_{it}-\sum_{j\in X}w_{ji}\right).
\]
At $e(X)$, add all enabled agents until closure stops, then repeat.
There are at most $n-|S\cup A|$ such expansions. Consequently every
closure change lies on a line $x=b/5+e(X)$; the offered agents' zero-deficit
lines have the same form. We split the feasible $(b,x)$ triangle by these
lines and then by $x=\xi$ for each breakpoint $\xi$ of the reachable
successor value. On every resulting cell the closure is fixed, the transfer
and retirement bills are affine, and the deterministic continuation uses
one affine segment.

The boundary values are attained. A weak-gain agent joins at equality, so
the closure on an activation line contains the closure approached from its
lower-gain side. Larger migrant sets weakly improve continuation value:
copy an action from a smaller set, omit offers to agents already present,
and use the positive edges to obtain a superset closure with no larger
transfer bill. Nonnegative flow and terminal rewards preserve this order
by backward induction. Seed bills are continuous at their zero-deficit
lines. Hence every fixed-action backup on a shared face weakly dominates
its adjacent one-sided limits. The polygon--fiber recursion therefore
returns an attained exact policy for this persistent-state instance family;
the artifact also checks polygon coverage and face values in rational
arithmetic. A $.05$ retirement grid and both single-lever restrictions
solve the same state transitions and offer menu.

\begin{center}
\footnotesize
\captionof{table}{Combined persistent-state and inherited-event check.
Each row has 16 paired three-date instances. Entries are joint-minus-comparator mean value gaps
$\pm$ 95\% Student-$t$ intervals; the grid column is exact minus grid value.}
\label{tab:integrated-persistent}
\begin{tabular}{crrr}
\toprule
Agents & vs. retirement & vs. offers & Grid $.05$ regret \\
\midrule
4 & $0.011\pm0.009$ & $0.912\pm0.032$ & $0.019\pm0.010$ \\
6 & $0.016\pm0.013$ & $2.299\pm0.043$ & $0.019\pm0.012$ \\
\bottomrule
\end{tabular}

\end{center}
All 32 paths reach full adoption. At four and six agents, 12 and 11 first
retirement choices lie outside the complete first-date primitive event set;
the same numbers of selected paths meet an inherited-state activation line
at a later date. Mean organic shares are 84.4\% and 92.7\%. The joint
policy strictly beats retirement alone on 9 and 7 instances, respectively,
and offers alone on all 16 instances at both sizes. The $.05$ grid loses
value on 11 instances at each size. Across the six paired mean comparisons
in the table, the largest Holm-adjusted two-sided $t$-test
$p$-value is $.0332$.

Seed 0 at four agents shows the entire mechanism on one path. At date 0,
the platform offers agent 0 and sets $x_0=11/20$, paying its $3/100$
deficit. At date 1, $b_1=x_0$ and the platform keeps $x_1=11/20$ with no
offer. The effective gain level is $u=x_1-b_1/5=11/25$; agent 1 enters,
then enables agent 2 at equality, and agent 2 enables agent 3. Thus the
optimal first retirement lies on the successor event line
$x=b/5+11/25$, although it is not a primitive event of any first-date
offer. The exact path value is $4.195$; its retirement-only and offers-only
values are $4.174$ and $3.260$. The raw paths record every offer,
retirement level, and reached migrant set.

\subsection{Complete exact sweep}
\begin{table*}[t]
\centering\small
\caption{Exact dynamic sweep, coupled regime. Gap is relative to unrestricted exact control.}
\begin{tabular}{lrrrrr}
\toprule
Policy & $n$ & Value $\pm$ 95\% CI & Cost & Target & Gap \\
\midrule
Joint greedy & 8 & 24.26 $\pm$ 0.02 & 2.02 & 1.00 & 0.00 \\
Myopic joint & 8 & 0.00 $\pm$ 0.00 & 0.00 & 0.00 & 24.26 \\
Exact joint (count) & 8 & 24.26 $\pm$ 0.02 & 2.02 & 1.00 & 0.00 \\
Exact joint & 8 & 24.26 $\pm$ 0.02 & 2.02 & 1.00 & 0.00 \\
Retirement only & 8 & 22.28 $\pm$ 0.00 & 4.00 & 1.00 & 1.98 \\
Seed only & 8 & 22.19 $\pm$ 0.09 & 4.10 & 1.00 & 2.07 \\
Uniform seeding & 8 & 10.40 $\pm$ 13.32 & 6.02 & 0.66 & 13.86 \\
Joint greedy & 10 & 30.83 $\pm$ 0.03 & 2.03 & 1.00 & 0.00 \\
Myopic joint & 10 & 30.83 $\pm$ 0.03 & 2.03 & 1.00 & 0.00 \\
Exact joint (count) & 10 & 30.83 $\pm$ 0.03 & 2.03 & 1.00 & 0.00 \\
Exact joint & 10 & 30.83 $\pm$ 0.03 & 2.03 & 1.00 & 0.00 \\
Retirement only & 10 & 28.85 $\pm$ 0.00 & 4.00 & 1.00 & 1.97 \\
Seed only & 10 & 28.74 $\pm$ 0.13 & 4.11 & 1.00 & 2.08 \\
Uniform seeding & 10 & 19.76 $\pm$ 18.28 & 5.56 & 0.80 & 11.06 \\
Joint greedy & 12 & 37.40 $\pm$ 0.02 & 2.02 & 1.00 & 0.00 \\
Myopic joint & 12 & 37.40 $\pm$ 0.02 & 2.02 & 1.00 & 0.00 \\
Exact joint (count) & 12 & 37.40 $\pm$ 0.02 & 2.02 & 1.00 & 0.00 \\
Retirement only & 12 & 35.42 $\pm$ 0.00 & 4.00 & 1.00 & 1.98 \\
Seed only & 12 & 35.35 $\pm$ 0.09 & 4.07 & 1.00 & 2.06 \\
Uniform seeding & 12 & 18.23 $\pm$ 27.39 & 5.55 & 0.62 & 19.17 \\
Joint greedy & 14 & 43.95 $\pm$ 0.01 & 2.04 & 1.00 & 0.00 \\
Myopic joint & 14 & 43.95 $\pm$ 0.01 & 2.04 & 1.00 & 0.00 \\
Exact joint (count) & 14 & 43.95 $\pm$ 0.01 & 2.04 & 1.00 & 0.00 \\
Retirement only & 14 & 41.99 $\pm$ 0.00 & 4.00 & 1.00 & 1.96 \\
Seed only & 14 & 41.82 $\pm$ 0.03 & 4.17 & 1.00 & 2.13 \\
Uniform seeding & 14 & 20.36 $\pm$ 31.29 & 6.59 & 0.61 & 23.60 \\
\bottomrule
\end{tabular}
\end{table*}
\begin{table*}[t]
\centering\small
\caption{Exact dynamic sweep, substitutable regime. Gap is relative to unrestricted exact control.}
\begin{tabular}{lrrrrr}
\toprule
Policy & $n$ & Value $\pm$ 95\% CI & Cost & Target & Gap \\
\midrule
Joint greedy & 8 & 25.28 $\pm$ 0.00 & 1.00 & 1.00 & 0.00 \\
Myopic joint & 8 & 25.28 $\pm$ 0.00 & 1.00 & 1.00 & 0.00 \\
Exact joint (count) & 8 & 25.28 $\pm$ 0.00 & 1.00 & 1.00 & 0.00 \\
Exact joint & 8 & 25.28 $\pm$ 0.00 & 1.00 & 1.00 & 0.00 \\
Retirement only & 8 & 25.28 $\pm$ 0.00 & 1.00 & 1.00 & 0.00 \\
Seed only & 8 & 25.26 $\pm$ 0.03 & 1.02 & 1.00 & 0.02 \\
Uniform seeding & 8 & 14.84 $\pm$ 13.32 & 5.01 & 0.81 & 10.44 \\
Joint greedy & 10 & 31.85 $\pm$ 0.00 & 1.00 & 1.00 & 0.00 \\
Myopic joint & 10 & 31.85 $\pm$ 0.00 & 1.00 & 1.00 & 0.00 \\
Exact joint (count) & 10 & 31.85 $\pm$ 0.00 & 1.00 & 1.00 & 0.00 \\
Exact joint & 10 & 31.85 $\pm$ 0.00 & 1.00 & 1.00 & 0.00 \\
Retirement only & 10 & 31.85 $\pm$ 0.00 & 1.00 & 1.00 & 0.00 \\
Seed only & 10 & 31.83 $\pm$ 0.01 & 1.02 & 1.00 & 0.02 \\
Uniform seeding & 10 & 13.14 $\pm$ 18.21 & 5.75 & 0.62 & 18.71 \\
Joint greedy & 12 & 38.42 $\pm$ 0.00 & 1.00 & 1.00 & 0.00 \\
Myopic joint & 12 & 38.42 $\pm$ 0.00 & 1.00 & 1.00 & 0.00 \\
Exact joint (count) & 12 & 38.42 $\pm$ 0.00 & 1.00 & 1.00 & 0.00 \\
Retirement only & 12 & 38.42 $\pm$ 0.00 & 1.00 & 1.00 & 0.00 \\
Seed only & 12 & 38.39 $\pm$ 0.01 & 1.04 & 1.00 & 0.04 \\
Uniform seeding & 12 & 11.61 $\pm$ 26.08 & 5.26 & 0.44 & 26.81 \\
Joint greedy & 14 & 44.99 $\pm$ 0.00 & 1.00 & 1.00 & 0.00 \\
Myopic joint & 14 & 44.99 $\pm$ 0.00 & 1.00 & 1.00 & 0.00 \\
Exact joint (count) & 14 & 44.99 $\pm$ 0.00 & 1.00 & 1.00 & 0.00 \\
Retirement only & 14 & 44.99 $\pm$ 0.00 & 1.00 & 1.00 & 0.00 \\
Seed only & 14 & 44.98 $\pm$ 0.02 & 1.01 & 1.00 & 0.01 \\
Uniform seeding & 14 & 3.41 $\pm$ 0.00 & 6.00 & 0.21 & 41.58 \\
\bottomrule
\end{tabular}
\end{table*}
\begin{table*}[t]
\centering\small
\caption{Exact dynamic sweep, weak\_cascade regime. Gap is relative to unrestricted exact control.}
\begin{tabular}{lrrrrr}
\toprule
Policy & $n$ & Value $\pm$ 95\% CI & Cost & Target & Gap \\
\midrule
Joint greedy & 8 & 22.28 $\pm$ 0.00 & 4.00 & 1.00 & 0.00 \\
Myopic joint & 8 & 0.00 $\pm$ 0.00 & 0.00 & 0.00 & 22.28 \\
Exact joint (count) & 8 & 22.28 $\pm$ 0.00 & 4.00 & 1.00 & 0.00 \\
Exact joint & 8 & 22.28 $\pm$ 0.00 & 4.00 & 1.00 & 0.00 \\
Retirement only & 8 & 22.28 $\pm$ 0.00 & 4.00 & 1.00 & 0.00 \\
Seed only & 8 & 3.41 $\pm$ 0.00 & 6.00 & 0.38 & 18.87 \\
Uniform seeding & 8 & 2.42 $\pm$ 1.82 & 7.07 & 0.38 & 19.86 \\
Joint greedy & 10 & 28.85 $\pm$ 0.00 & 4.00 & 1.00 & 0.00 \\
Myopic joint & 10 & 0.00 $\pm$ 0.00 & 0.00 & 0.00 & 28.85 \\
Exact joint (count) & 10 & 28.85 $\pm$ 0.00 & 4.00 & 1.00 & 0.00 \\
Exact joint & 10 & 28.85 $\pm$ 0.00 & 4.00 & 1.00 & 0.00 \\
Retirement only & 10 & 28.85 $\pm$ 0.00 & 4.00 & 1.00 & 0.00 \\
Seed only & 10 & 3.41 $\pm$ 0.00 & 6.00 & 0.30 & 25.44 \\
Uniform seeding & 10 & 2.39 $\pm$ 1.89 & 7.07 & 0.30 & 26.46 \\
Joint greedy & 12 & 35.42 $\pm$ 0.00 & 4.00 & 1.00 & 0.00 \\
Myopic joint & 12 & 0.00 $\pm$ 0.00 & 0.00 & 0.00 & 35.42 \\
Exact joint (count) & 12 & 35.42 $\pm$ 0.00 & 4.00 & 1.00 & 0.00 \\
Retirement only & 12 & 35.42 $\pm$ 0.00 & 4.00 & 1.00 & 0.00 \\
Seed only & 12 & 3.41 $\pm$ 0.00 & 6.00 & 0.25 & 32.01 \\
Uniform seeding & 12 & 3.41 $\pm$ 0.00 & 6.00 & 0.25 & 32.01 \\
Joint greedy & 14 & 41.99 $\pm$ 0.00 & 4.00 & 1.00 & 0.00 \\
Myopic joint & 14 & 0.00 $\pm$ 0.00 & 0.00 & 0.00 & 41.99 \\
Exact joint (count) & 14 & 41.99 $\pm$ 0.00 & 4.00 & 1.00 & 0.00 \\
Retirement only & 14 & 41.99 $\pm$ 0.00 & 4.00 & 1.00 & 0.00 \\
Seed only & 14 & 3.41 $\pm$ 0.00 & 6.00 & 0.21 & 38.58 \\
Uniform seeding & 14 & 2.92 $\pm$ 1.57 & 6.52 & 0.21 & 39.07 \\
\bottomrule
\end{tabular}
\end{table*}

In the coupled regime, a seeded leader activates the bridge in one round and
followers in the next. Greedy matches exact throughout the four tested sizes, and
joint control saves roughly two units of intervention cost while improving
discounted value over each restricted optimum. The myopic policy fails completely at
$n=8$ but happens to select the dynamic action at larger sizes. In the substitutable
regime, inexpensive retirement makes joint, myopic, and retirement-only policies
coincide. In the weak-cascade regime, exact joint selects full retirement while
myopic refuses the temporarily costly action and obtains zero value. These regimes
show separately that the value of joint levers and the value of foresight need not
coincide.

\subsection{Complete quotient-scaling sweep}
\begin{table*}[t]
\centering
\caption{Direct count-state solver. Total states include migrant counts, legacy
level, and information state; gap is labeled-versus-count value where both run.}
\begin{tabular}{rrrrrrr}
\toprule
$n$ & Budget & Total states & Visited & Actions & Closure calls & Value gap \\
\midrule
8 & 1 & 144 & 25 & 57 & 57 & 0.0e+00 \\
100 & 2 & 15309 & 64 & 234 & 234 & -- \\
200 & 3 & 59409 & 115 & 630 & 630 & -- \\
300 & 4 & 132309 & 181 & 1395 & 1395 & -- \\
500 & 5 & 364509 & 262 & 2709 & 2709 & -- \\
\bottomrule
\end{tabular}

\end{table*}
The total quotient upper bound grows from 144 at $n=8$ to 364,509 at $n=500$,
while the seed-count budget grows from one to five. The horizon-two reachable
subproblem consequently grows from 25 states and 57 actions to 262 states and
2,709 actions; mean $n=500$ time is under 75 seconds and traced peak memory is about
.36 MB under Python's \verb|tracemalloc|. This family stresses count-state work:
organic adoption is zero and final adoption falls to 2\% at $n=500$.
At $n=8$, labeled and quotient values agree exactly, confirming lossless
aggregation for the tested case. The reported counts use the specified
count-action menu.

\subsection{Random heterogeneous networks and interval estimation}
The network study uses 16 fixed graph seeds, ten agents, and a four-period horizon.
Types are shuffled evenly. Same-type edges appear with probability .48 and cross-
type edges with probability .22; positive weights are uniform on $[.48,.82]$,
with a .08 source increment for core agents. Each isolated target receives one
random incoming edge. Base deficits are uniform on $[2.15,2.45]$ with a .08 core
reduction. At legacy levels $(2,1,0)$ the retirement relief is $(0,1.15,2.60)$
and retirement potential is $(0,.8,6)$. Platform flow and terminal values are .05
and 2.0 per migrant. Before the final control date, each agent's join-minus-wait
gain includes the known continuation term $\beta(.35)$, representing one-period
early access to the destination; it is zero at the final date. Exact dynamic,
seed-only, and myopic policies enumerate all $2^{10}$
seed subsets at every feasible level and reachable state; greedy receding uses the
cost-aware oracle.

For estimation, each nonzero weight and threshold receives $m\in\{8,32,128,512\}$
independent observations with additive noise uniform on $[-.25,.25]$. With $K$
estimated coefficients and familywise error $\alpha=.05$, we use the simultaneous
Hoeffding radius
\[
\rho_m=.25\sqrt{2\log(2K/\alpha)/m}.
\]
Known nonnegativity truncates lower edge endpoints at zero. Summing coefficient
endpoints produces set- and agent-specific gain intervals while preserving
complementarity. The complete results are in the main-paper network and
robustness tables; all 64 realized simultaneous intervals cover their
generating coefficients. The certificate audit evaluates a one-step discounted
backup on a tractable menu: no seed, singletons, and one greedy multi-seed
candidate per level. Robust
actions differ from nominal actions in 93.8\%,
93.8\%, 68.8\%, and 25.0\% of graph runs as $m$ increases, while mean robust
regret falls from 2.97 to .46. This regret charges the selected action's robust
transfer, so it combines action-selection loss with conservative overpayment.

\begin{table}[t]
\centering
\caption{Matched $n=8$, horizon-three sensitivity over the same 16 graph seeds.
``Cont.'' is the participant early-access continuation term; $\Delta$ is dynamic
joint minus full-action myopic joint. Both policies enumerate all seed subsets.}
\label{tab:network-sensitivity}
\resizebox{\linewidth}{!}{\begin{tabular}{lrrrr}
\toprule
Payoff & Cont. & Dynamic & Myopic & Paired $\Delta$ \\
\midrule
Balanced & 0.00 & 16.71 & 10.84 & 5.87$\pm$4.17 \\
Balanced & 0.35 & 18.41 & 18.38 & 0.03$\pm$0.04 \\
Delayed & 0.00 & 11.71 & 0.00 & 11.71$\pm$0.30 \\
Delayed & 0.35 & 12.98 & 0.00 & 12.98$\pm$0.20 \\
\bottomrule
\end{tabular}
}
\end{table}
Delayed platform payoff generates a large dynamic--myopic gap even with zero
participant continuation, whereas under balanced payoff the $.35$ continuation
term makes both policies act early and the gap is indistinguishable from zero.
Within the delayed regime, adding continuation raises dynamic value from 11.71 to
12.98, lowers intervention cost from 2.87 to 1.76 (paired reduction
$1.11\pm.21$), and raises organic share from .61 to .76 (paired increase
$.15\pm.06$). Delayed timing therefore strongly amplifies and stabilizes the
value of foresight; participant continuation changes the cost and cascade through
which foresight is implemented.

\subsection{Continuous-retirement breakpoint benchmark}
Consider the fixed seed set $A=\{a\}$, retirement intensity $x\in[0,1]$,
$h_a(S;A)=-.43$, and a follower with
$h_b(X;A)=-.63+.30\mathbf 1\{a\in X\}$; both slopes are $q_i=1$.
The full-adoption target first becomes feasible at the cascade event $x_A=.33$.
With $r(x)=.5x$, the action-consistent seed bill is $[.43-x]_+$, so total
cost on the feasible interval decreases until the seed zero-deficit kink .43 and
increases thereafter. The exact breakpoint solution is therefore $x^*=.43$ with
cost .215. A coarse policy grid $\{0,.5,1\}$ returns .5 with cost .25, 16.3\%
higher. This small example isolates the discretization error removed by the
breakpoint theorem.

\begin{table}[t]
\centering
\caption{Continuous affine retirement on 16 random networks. Regret is grid
cost minus exact breakpoint cost, divided by exact cost; intervals are paired
Student-$t$ 95\% CIs.}
\label{tab:continuous-breakpoint}
\begin{tabular}{rrrr}
\toprule
Grid & Exact cost & Grid cost & Rel. regret \\
\midrule
0.10 & 2.90 & 2.96 & 2.2$\pm$0.7\% \\
0.25 & 2.90 & 3.05 & 5.6$\pm$1.9\% \\
0.50 & 2.90 & 3.11 & 7.7$\pm$2.7\% \\
\bottomrule
\end{tabular}

\end{table}
Across all three resolutions every graph has strictly positive grid regret. The
exact solver's 2,647 mean cost candidates are endogenous cascade, transfer, and
retirement kinks. It also performs 1,710 mean cascade-event expansions across all
seed sets; the comparison therefore establishes exactness and removes analyst-grid
error on the tested instances. The $.10$, $.25$, and $.50$ grids evaluate
11,264, 5,120, and 3,072 actions, respectively; these counts measure grid
actions rather than geometric candidates.

\begin{figure}[t]
\centering
\includegraphics[width=\linewidth]{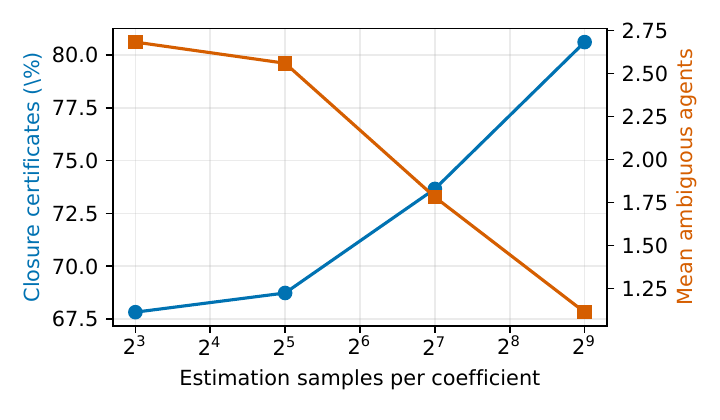}
\caption{More coefficient observations shrink heterogeneous gain intervals,
increase exact-closure certificates, and localize fewer ambiguous agents.}
\end{figure}

\subsection{Complete advertising ablations}
Baseline joint control improves value over seed-only by $4.22\pm0.59$ and over
retirement-only by $4.55\pm0.37$ in paired comparisons. Removing the legacy option
makes every policy identical, removing retirement makes joint equal seed-only, and
removing targeting makes joint equal retirement-only. Baseline joint and myopic
coincide, but weakening cascades creates a $4.89\pm0.20$ joint advantage over
myopic. Threshold complementarity produces a measured violation of 38: joint
control remains empirically strongest, while the measured violation excludes
the submodular greedy ratio. Reversed values and altered adaptation change the
payoffs and selected policies.

\paragraph{Complete advertising parameterization.}
There are eight head and 32 tail agents. Values are zero-clipped Gaussian draws with means
8 and 4 and standard deviation 1. The destination has reserve .1 and
\texttt{bid\_multipliers} $(.4,.6,.8,1.0)$. EXP3 uses learning rate .12,
exploration .08, and reward clipping bound 12; public belief $\mu$ adds
\texttt{adaptation\_rounds}\allowbreak\texttt{\_per\_belief} $=4$ warm-up rounds.
The legacy router uses \texttt{legacy\_share}\allowbreak\texttt{\_step} $=.12$,
capacity $\max\{1,\lambda\}$, and take rate .2.
The controller discount is $\beta=.95$; participant continuation is zero in this
case, so foresight enters through platform control rather than bidder migration gains.
The type switching cost is 1.5 for head and .8 for tail; institutional friction is
$.8\lambda$. The exogenous migration-coordination gain is 8.5 after a head advertiser migrates.
The retirement potential for levels $(2,1,0)$ is $(0,1,10)$. At each controller
date the targeted action set contains no seed or one remaining named advertiser;
the type-blind comparator must offer all remaining advertisers. In the Bellman notation, $R$ is gross split-channel revenue and $r+D$ is the retirement-plus-transfer bill; the implementation's stage-reward callback returns their difference. Terminal value is twice
final revenue, and the reported adoption column is not a hard constraint.

The market oracle uses 80 impression rounds per state query, with fresh value
draws and bidders adapting between rounds. For
each round it draws one value for every advertiser, then routes the impression
to the legacy channel with probability $\min\{.95,.12\lambda\}$ and to the
first-price pool otherwise. Only waiting agents can use the legacy channel;
only migrated agents can bid in the new pool. Legacy service selects the highest
valued $\max\{1,\lambda\}$ eligible agents, breaking ties by identifier, and
charges each served agent $.2v_i$, so its utility is $.8v_i$. In the destination,
the highest bid at least $.1$ wins, pays its own bid, and receives utility
$v_i-b_i$; all other agents receive zero that round. The oracle averages
channel revenue and participant utility over the 80 rounds. A separate
\texttt{numpy.default\_rng} is initialized with run seed $s+1009\mu$ for public
state $\mu$; bidder EXP3 weights start equal, receive $4\mu$ warm-up rounds,
and then generate the reported 80 rounds. The controller starts from no
migrants, legacy level 2, and $\mu=0$; after each decision it carries forward
the closure, chosen legacy level, and $\mu+1$. The 16 run seeds are 11, 29,
47, 83, 101, 127, 149, 173, 197, 223, 251, 277, 307, 331, 359, and 389;
per-run results are in the accompanying code package.

\subsection{Audience-segmented market-size check}
This second auction scenario uses $n\in\{40,80,160\}$ advertisers while
keeping the head share at 20\%. The old-channel priority
capacity scales with the population: legacy level $\lambda$ serves at most
$\max\{1,(n/40)\lambda\}$ eligible advertisers, so level 2 serves 2, 4, or
8 advertisers, respectively. Forty percent of impressions are tail-niche
impressions eligible only for tail advertisers; the rest are open to both
types. In either segment, the destination remains a first-price auction and
the legacy channel retains its priority and take-rate rule. These choices
keep the old-channel service fraction and the possibility of tail wins
comparable as the number of advertisers grows.

Each market uses 80 impressions per oracle query, the same two controller
dates, the 16 baseline run seeds, and the same head and tail value distributions,
EXP3 parameters, retirement potential, and integration costs as above. The
platform chooses among no offer and one eligible named offer at each feasible
legacy level. Type exchangeability makes the count-state dynamic program
exact for this declared menu. We compare joint control with offers-only and
retirement-only on each seeded market. A matched $\kappa=0$ run isolates the
role of the specified coordination benefit. The generator, all policy paths,
per-instance outcomes, and paired summary are in the artifact.

Table~\ref{tab:advertising-scale} reports positive paired joint-control gaps
at every tested market size. Each of the six gap comparisons is positive in
all 16 paired runs, with a two-sided paired $t$-test $p<10^{-6}$.
All baseline runs reach full final adoption;
the mean organic shares are 97.5\%, 98.8\%, and 99.4\% as size grows.
Removing the coordination benefit lowers mean final adoption to 76.4\%,
81.7\%, and 56.7\%. These comparisons locate the role of the explicit
coordination term in the modeled transition.

\subsection{Fixed-capacity reference market}
We also test a market with 200 head and 800 tail advertisers. This setting
keeps the legacy channel's per-opportunity service capacity fixed as the
advertiser pool grows: levels 2 and 1 serve at most two and one waiting
advertisers, respectively. The 20\% head share, 40\% tail-niche traffic,
value distributions, first-price bidding oracle, 80 impression rounds per
query, two controller dates, retirement costs, integration costs, and
coordination gain are the same as above. The 16 baseline seeds and three
policies are paired. Type exchangeability again permits exact count-state
control for the declared one-offer menu; the joint controller evaluates
125 count actions on average.

Joint value is $27.18\pm.70$ on the planning draws, exceeding offers alone
by $3.43\pm.72$ and retirement alone by $7.19\pm2.10$ (paired 95\%
Student-$t$ intervals). Every joint path reaches full final adoption, with
99.9\% of entrants organic. We then hold each selected two-date path fixed
and replay it on auction draws initialized at the planning seed plus
1,000,003. Replay joint value is $27.00\pm.48$; paired gaps are
$2.96\pm.73$ over offers alone and $7.62\pm2.32$ over retirement alone.
Both gaps are positive on all 16 seeds, and every replayed joint path reaches
full adoption. The artifact includes every planned and replayed policy value,
selected action path, and fixed configuration.

\begin{table*}[t]
\centering\footnotesize
\caption{All advertising policy--ablation cells over 16 seeds. ``Violation'' is
the largest measured diminishing-returns violation; positive values remove the
greedy guarantee.}
\begin{tabular}{llrrrr}
\toprule
Setting & Policy & Value & Revenue & Target & Violation \\
\midrule
altered\_adaptation & joint\_dynamic & 26.01 & 7.40 & 1.00 & 0.00 \\
altered\_adaptation & myopic\_joint & 26.01 & 7.40 & 1.00 & 0.00 \\
altered\_adaptation & retirement\_only & 21.65 & 8.40 & 1.00 & 0.00 \\
altered\_adaptation & seed\_only & 21.79 & 6.43 & 1.00 & 0.00 \\
altered\_adaptation & type\_blind & 21.65 & 8.40 & 1.00 & 0.00 \\
baseline & joint\_dynamic & 26.19 & 7.40 & 1.00 & 0.00 \\
baseline & myopic\_joint & 26.19 & 7.40 & 1.00 & 0.00 \\
baseline & retirement\_only & 21.64 & 8.40 & 1.00 & 0.00 \\
baseline & seed\_only & 21.97 & 6.43 & 1.00 & 0.00 \\
baseline & type\_blind & 21.64 & 8.40 & 1.00 & 0.00 \\
no\_composition & joint\_dynamic & 24.18 & 6.74 & 0.84 & 27.12 \\
no\_composition & myopic\_joint & 24.17 & 6.74 & 0.85 & 27.12 \\
no\_composition & retirement\_only & 23.55 & 6.83 & 0.82 & 27.12 \\
no\_composition & seed\_only & 20.20 & 5.78 & 1.00 & 27.12 \\
no\_composition & type\_blind & 23.55 & 6.83 & 0.82 & 27.12 \\
no\_legacy\_option & joint\_dynamic & 31.64 & 8.40 & 1.00 & 0.00 \\
no\_legacy\_option & myopic\_joint & 31.64 & 8.40 & 1.00 & 0.00 \\
no\_legacy\_option & retirement\_only & 31.64 & 8.40 & 1.00 & 0.00 \\
no\_legacy\_option & seed\_only & 31.64 & 8.40 & 1.00 & 0.00 \\
no\_legacy\_option & type\_blind & 31.64 & 8.40 & 1.00 & 0.00 \\
no\_retirement & joint\_dynamic & 21.97 & 6.43 & 1.00 & 0.00 \\
no\_retirement & myopic\_joint & 21.97 & 6.43 & 1.00 & 0.00 \\
no\_retirement & retirement\_only & 3.25 & 0.86 & 0.00 & 0.00 \\
no\_retirement & seed\_only & 21.97 & 6.43 & 1.00 & 0.00 \\
no\_retirement & type\_blind & 3.25 & 0.86 & 0.00 & 0.00 \\
no\_targeting & joint\_dynamic & 21.64 & 8.40 & 1.00 & 0.00 \\
no\_targeting & myopic\_joint & 3.25 & 0.86 & 0.00 & 0.00 \\
no\_targeting & retirement\_only & 21.64 & 8.40 & 1.00 & 0.00 \\
no\_targeting & seed\_only & 3.25 & 0.86 & 0.00 & 0.00 \\
no\_targeting & type\_blind & 21.64 & 8.40 & 1.00 & 0.00 \\
reversed\_values & joint\_dynamic & 30.65 & 8.44 & 0.80 & 31.00 \\
reversed\_values & myopic\_joint & 30.51 & 8.35 & 0.80 & 31.00 \\
reversed\_values & retirement\_only & 30.65 & 8.44 & 0.80 & 31.00 \\
reversed\_values & seed\_only & 26.38 & 7.34 & 0.94 & 31.00 \\
reversed\_values & type\_blind & 30.65 & 8.44 & 0.80 & 31.00 \\
strengthened\_cascade & joint\_dynamic & 26.19 & 7.40 & 1.00 & 0.00 \\
strengthened\_cascade & myopic\_joint & 26.19 & 7.40 & 1.00 & 0.00 \\
strengthened\_cascade & retirement\_only & 21.64 & 8.40 & 1.00 & 0.00 \\
strengthened\_cascade & seed\_only & 21.97 & 6.43 & 1.00 & 0.00 \\
strengthened\_cascade & type\_blind & 21.64 & 8.40 & 1.00 & 0.00 \\
threshold\_complementarity & joint\_dynamic & 22.18 & 6.68 & 1.00 & 38.00 \\
threshold\_complementarity & myopic\_joint & 22.12 & 6.09 & 1.00 & 38.00 \\
threshold\_complementarity & retirement\_only & 21.64 & 8.40 & 1.00 & 38.00 \\
threshold\_complementarity & seed\_only & 18.09 & 5.61 & 1.00 & 38.00 \\
threshold\_complementarity & type\_blind & 21.64 & 8.40 & 1.00 & 38.00 \\
weak\_cascade & joint\_dynamic & 21.78 & 8.44 & 0.52 & 0.00 \\
weak\_cascade & myopic\_joint & 16.89 & 4.86 & 0.03 & 0.00 \\
weak\_cascade & retirement\_only & 21.64 & 8.40 & 1.00 & 0.00 \\
weak\_cascade & seed\_only & 16.21 & 4.88 & 0.03 & 0.00 \\
weak\_cascade & type\_blind & 21.64 & 8.40 & 1.00 & 0.00 \\
\bottomrule
\end{tabular}

\vspace{5pt}
\caption{Audience-segmented markets, 16 paired seeds per size. Values and policy gaps are means $\pm$ 95\% Student-$t$ intervals. The last column gives final adoption at $\kappa=0$.}
\label{tab:advertising-scale}
\resizebox{0.68\textwidth}{!}{%
\begin{tabular}{rrrrr}
\toprule
Advertisers & Joint value & Gap: offers & Gap: retirement & Adopt. at $\kappa=0$ \\
\midrule
40 & $21.52\pm0.35$ & $3.71\pm0.48$ & $6.55\pm1.62$ & $76.4\%$ \\
80 & $23.35\pm0.32$ & $3.99\pm0.64$ & $6.35\pm1.64$ & $81.7\%$ \\
160 & $24.52\pm0.47$ & $3.65\pm0.62$ & $5.72\pm1.27$ & $56.7\%$ \\
\bottomrule
\end{tabular}%
}

\end{table*}

\subsection{Price distributions from iPinYou}
We also evaluate the 80- and 160-advertiser markets with two price distributions
from the iPinYou real-time bidding (RTB) competition logs~\cite{liao2014ipinyou}. We use the
advertiser-1458 test split and retain the paying-price fields for ad exchanges
1 and 3: 215,588 and 208,318 records, respectively. Their medians are
53 and 70; their 10th--90th percentile spans are 16--154 and 26--80
in the released price units. The artifact contains the complete
price-frequency tables and the extraction script.

For exchange $e$, let $P_e$ have the empirical paying-price frequency
distribution and let $\bar P_e$ be its mean. Each auction round draws
$P_e/\bar P_e$ once and multiplies all advertisers' independently drawn
baseline values by that common opportunity factor. This preserves the existing
head and tail mean scales while replacing the constant opportunity scale with
the observed price variation. The iPinYou logs come from historical auctions;
the destination first-price bids and payments are computed by our market oracle.
Every policy uses the same 16 paired run seeds, 80 auction rounds per oracle
query, and the baseline migration parameters. The four cells cross the two
exchanges with 80 and 160 advertisers. After planning, we replay each chosen
two-date action path with an independent market stream initialized at its
planning seed plus 1,000,003. The replay recomputes migration closure, payments,
and revenue. If a planned target has already migrated in the replay, its offer
is omitted; the planned retirement levels are kept. The comparison therefore
measures the selected paths under new draws.

\begin{center}
\footnotesize
\captionof{table}{Independent action-path replay under iPinYou price variation,
16 paired seeds per cell. Ex. identifies the ad exchange and $n$ the advertiser
count. Values and gaps are means $\pm$ 95\% Student-$t$ intervals; gap
intervals use paired differences.}
\label{tab:ipinyou-scale}
\begin{tabular}{@{}rrccc@{}}
\toprule
Ex. & $n$ & Joint value & vs. offers & vs. retirement \\
\midrule
1 & 80 & $22.25\pm1.09$ & $3.32\pm1.41$ & $10.32\pm2.87$ \\
1 & 160 & $24.18\pm.79$ & $5.29\pm1.13$ & $9.34\pm2.29$ \\
3 & 80 & $22.69\pm.79$ & $4.00\pm1.06$ & $8.58\pm1.97$ \\
3 & 160 & $24.09\pm.67$ & $5.00\pm.90$ & $9.20\pm2.32$ \\
\bottomrule
\end{tabular}
\end{center}
Across these eight comparisons, the largest Holm-adjusted two-sided paired
$t$-test $p$-value is $1.57\times10^{-4}$. Five comparisons have positive
gaps on all 16 seeds, two on 15, and one on 14. The joint-control action paths
retain positive value gaps under both historical paying-price distributions at
both market sizes.

\subsection{Observed-price markets with larger advertiser pools}
We apply the two iPinYou exchange-price distributions to three advertiser
pools. The pools contain 200 head and 800 tail advertisers, 483 head and
1,934 tail advertisers, and 1,027 head and 4,110 tail advertisers,
respectively, keeping the head share near 20\%. At legacy levels 2 and 1,
the old channel serves at most two
and one waiting advertisers per opportunity, regardless of pool size.
Each of the 80 auction rounds draws the opportunity factor $P_e/\bar P_e$
defined above. The first-price oracle then computes destination bids,
payments, and migration gains. All three pools use the same value
distributions, two controller dates, three policies, and 16 paired seeds
per exchange. Within-type exchangeability makes the count-state controller
exact for the declared one-offer menu at all three sizes. For a planning seed
$s$, we replay each selected two-date path
on four independent auction streams initialized at
$s+1{,}000{,}003+j\cdot10{,}000{,}019$ for $j=0,1,2,3$. The mean of those
four values is one observation in the paired comparison across 16 seeds.

\begin{center}
\footnotesize
\captionof{table}{Independent replay under iPinYou exchange-price
distributions. Each size--exchange cell has 16 paired seeds, with four
independent replay streams per selected path. Values and gaps are means
$\pm$ 95\% Student-$t$ intervals; gaps use paired differences.}
\label{tab:large-ipinyou}
\resizebox{\linewidth}{!}{\begin{tabular}{rrccc}
\toprule
Advertisers & Exchange & Joint value & vs. offers & vs. retirement \\
\midrule
1,000 & 1 & $27.14\pm0.71$ & $3.78\pm0.82$ & $8.60\pm1.67$ \\
1,000 & 3 & $27.44\pm0.38$ & $4.02\pm0.58$ & $9.70\pm2.61$ \\
2,417 & 1 & $27.38\pm0.94$ & $3.18\pm1.33$ & $9.73\pm4.10$ \\
2,417 & 3 & $27.92\pm0.50$ & $3.79\pm0.76$ & $8.58\pm2.88$ \\
5,137 & 1 & $28.02\pm2.06$ & $2.67\pm2.14$ & $10.00\pm4.41$ \\
5,137 & 3 & $28.84\pm1.23$ & $3.43\pm1.40$ & $7.96\pm1.78$ \\
\bottomrule
\end{tabular}
}
\end{center}
All 12 paired gap intervals have positive lower bounds. At the largest pool,
joint control gains $2.67\pm2.14$ and $3.43\pm1.40$ over offers alone on
exchanges 1 and 3, respectively, and $10.00\pm4.41$ and $7.96\pm1.78$
over retirement alone. Mean final joint adoption across the six
size--exchange cells ranges from 98.1\% to 100\%.

\subsection{Market-setting sensitivity}
The sensitivity check varies the sources of coordination and market
heterogeneity that matter to this migration decision. Platform-migration work
studies how externalities and switching costs affect departure from an
incumbent~\cite{biglaiser2022migrating,siciliani2019switching}; RTB market
studies vary advertiser count and audience
segmentation~\cite{qin2017segmentation}. We test four corresponding
one-factor shifts around our baseline: reduce the coordination gain $\kappa$
from 8.5 to 4.25, reduce the head share from 20\% to 10\%, increase the
tail-niche impression share from 40\% to 60\%, or multiply both type-specific
switching costs by 1.25. Each case retains 80 advertisers, both iPinYou
exchange-price distributions, and 16 paired seeds. We resolve all three
policies in each case, then fix and replay their selected two-date action
paths using the independent seed offset above. The table reports the resulting
paired comparisons; the artifact retains every selected action and replay.

\begin{center}
\footnotesize
\captionof{table}{Paired value gaps in the market-setting sensitivity check.
Each cell has 16 independently replayed paths; entries give mean $\pm$ 95\%
Student-$t$ intervals for joint control minus a single-lever policy.
``Ex.'' identifies the iPinYou ad exchange.}
\label{tab:ipinyou-sensitivity}
\begin{tabular}{@{}lrrr@{}}
\toprule
Setting & Ex. & vs. offers & vs. retirement \\
\midrule
Lower $\kappa$ & 1 & $3.32\pm1.41$ & $10.32\pm2.87$ \\
Lower $\kappa$ & 3 & $4.00\pm1.06$ & $8.58\pm1.97$ \\
Fewer heads & 1 & $4.50\pm1.32$ & $6.82\pm2.19$ \\
Fewer heads & 3 & $4.14\pm0.99$ & $6.73\pm2.23$ \\
More niche ads & 1 & $2.41\pm0.95$ & $8.16\pm1.15$ \\
More niche ads & 3 & $2.99\pm0.88$ & $8.76\pm1.02$ \\
Higher costs & 1 & $3.32\pm1.41$ & $10.98\pm3.81$ \\
Higher costs & 3 & $4.00\pm1.06$ & $10.44\pm2.05$ \\
\bottomrule
\end{tabular}

\end{center}
All 16 intervals have positive lower bounds, and the largest Holm-adjusted
two-sided paired $t$-test $p$-value is $3.01\times10^{-4}$. The smallest
gap occurs when tail-niche impressions become more frequent: joint control
still gains $2.41\pm.95$ over offers alone on exchange 1. Halving $\kappa$
leaves the joint-control paths unchanged on these instances; the offers-only
path changes for seed 83 on each exchange: it adds a second paid offer and
ends at 82.5\% adoption, while the joint path retains full adoption. The
head-share, niche-share, and switching-cost cases probe other market responses.

\subsection{Deployment and information acquisition}
A deployment must estimate outside-option curves under retirement, switching costs
and feasible credits, composition effects on participant and platform values, and
learning or repeated-bidding transitions. Randomized rollout or quasi-experimental
variation may identify parts of these objects. Given valid intervals, agents in
$C^U\setminus C^L$ can alter the current transition. Early ambiguous activation
layers are therefore natural measurement priorities: resolving one predecessor
can certify multiple downstream moves. This suggests measuring early ambiguous
thresholds first.
Organic share quantifies how many entrants follow the paid seeds. Transfers can
be redistributive and retirement can harm participants who lose the incumbent
option. Welfare, budget, service, or fairness objectives can be placed in $R$, $H$,
and the feasible action set.
Likewise, count aggregation is valid only if relabeling within a declared type
preserves costs, rewards, transitions, and feasible actions.

\subsection{Executable boundary checks}
Tests cover activation-order invariance, the substitute witness, the $2$ versus
$2k$ construction, zero-cost and infeasible cases, valid count aggregation,
first-price payment, and deterministic replay.

\end{document}